\documentclass{article} %
\pdfoutput=1
\usepackage{iclr2027_conference}
\usepackage[scaled=0.93]{newpxtext} %
\usepackage[scaled=0.93]{newpxmath} %

\usepackage{amsmath,amsfonts,bm}

\def\eqref#1{equation~\ref{#1}}

\def\1{\bm{1}}

\DeclareMathAlphabet{\mathsfit}{\encodingdefault}{\sfdefault}{m}{sl}
\SetMathAlphabet{\mathsfit}{bold}{\encodingdefault}{\sfdefault}{bx}{n}

\newcommand{\E}{\mathbb{E}}

\usepackage{url}
\usepackage{graphicx}
\usepackage{booktabs}
\usepackage{enumitem}
\usepackage{algorithm}
\usepackage[noend]{algpseudocode}
\usepackage{hyperref}
\usepackage[table]{xcolor}
\usepackage{placeins} %
\definecolor{oursrow}{HTML}{ECF3FF} %
\definecolor{grouplabel}{HTML}{555555} %
\definecolor{neededred}{HTML}{C62828} %
\newcommand{\hdr}[1]{{\fontsize{7.5}{9}\selectfont #1}}
\newcommand{\tabgroupwide}[2]{\multicolumn{#1}{@{}l}{\textcolor{grouplabel}{\textit{#2}}} \\}
\newcommand{\ours}{\rowcolor{oursrow}}

\title{Polyphase Looped Language Models}
\runningtitle{Polyphase Looped Language Models}

\author{%
{\fontsize{9.5}{11.4}\selectfont\textbf{Zekun Wang$^{1,}$\thanks{Equal contribution. Correspondence to: \texttt{zekun@gatech.edu}.}\phantom{$^{\ast}$}, Shijie Geng$^{2,\ast}$, Huiyuan Chen$^{3,\ast}$, Chuanneng Sun$^{2}$, Zekai Wang$^{4}$, Yingqiang Ge$^{2}$}}
\vspace{0.05in}\\
$^{1}$Georgia Institute of Technology\\
$^{2}$Rutgers University\\
$^{3}$Case Western Reserve University\\
$^{4}$Massachusetts Institute of Technology\vspace{-0.1in}
}

\iclrfinalcopy
\begin{document}

\maketitle
\begingroup\renewcommand{\thefootnote}{}\footnotetext{Code: \url{https://github.com/ndrsn0208/Polyphase-Looped-Language-Models}}\endgroup

\begin{abstract}
A language model can be viewed as a latent-variable model that infers a latent state from the context and decodes the next token from it.
Looped language models use looping as an inductive bias for this inference.
They apply one block of layers to the latent state repeatedly, so that the state converges before the next token is decoded, in the hope of better reasoning.
No matter how many rounds the loop runs, the state it converges to is a point estimate of the latent state.
People, in contrast, are thought to hold a distribution over explanations of what they observe rather than a single explanation, and to judge from a few samples of it.
Inspired by this, we estimate the distribution of the latent state.
Sampling the latent state directly is costly, since each sample needs a run of the loop of its own.
A polyphase looped language model instead parameterizes a neighborhood of the state that its loop has reached with a sinusoidal embedding of a phase, and computes $K$ states in this neighborhood side by side in one forward pass.
It predicts with the average of their next-token distributions and is trained on the negative log-likelihood of this average.
From 140M to 1.3B parameters, polyphase models reach a lower validation loss and a higher LAMBADA accuracy and CORE than the looped language model Parcae with the same parameters and training tokens, and their training remains stable without any of the techniques that prior looped language models rely on.
A model that decodes one state under the same training is comparable to Parcae.
Polyphase models also reach the final loss of Parcae with fewer training tokens and generate tokens faster.
Directly after pretraining, they score higher than Parcae on ARC, HellaSwag, PIQA and BBH at every size.
After the same post-training on math problems, they solve more problems of GSM8K and MATH-500 at 370M parameters and above.
\end{abstract}

\section{Introduction}
\label{sec:introduction}

\suppressfloats[t] %
\begin{figure}[t]
\centering
\includegraphics{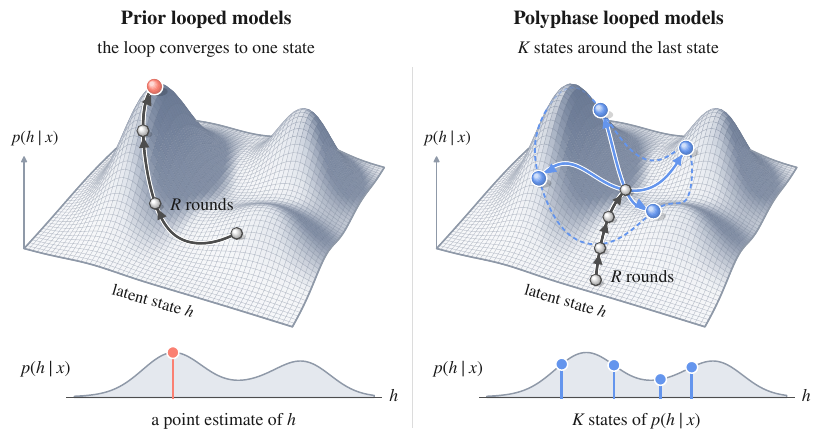}
\caption{A point estimate and $K$ states under one distribution $p(h \mid x)$ of the latent state, which both panels draw as a surface over two dimensions of the latent state and, below it, as a curve over one. Prior looped language models \citep{geiping2025scaling,prairie2026parcae} run the loop so that the state converges and decode this one state, a point estimate of the latent state. A polyphase looped language model runs $R$ rounds, parameterizes a neighborhood of the last state (dashed curve) and computes $K$ states in it, each with one more round from the last state shifted by its own phase, and predicts with the average of the next-token distributions decoded from them. Each ball is the state after one round of the loop, and a colored ball is a state that is decoded.} \vspace{-0.1in}
\label{fig:overview}
\end{figure}

A language model is pretrained to predict the next token of broad text \citep{brown2020language}, and its ability to reason is strengthened afterwards.
Chain-of-thought prompting has the model write the intermediate steps of a problem \citep{wei2022chain}, and post-training fine-tunes it on written chains of reasoning or rewards the outcome of the chains it writes \citep{zelikman2022star,guo2025deepseek,kumar2025llm}.
In both cases the reasoning is carried by the tokens that the model writes, while each of these tokens is still decoded from a latent state that the model infers in one pass over the context.

Human reasoning is described differently in cognitive science, where language is held to serve communication rather than thought \citep{fedorenko2024language} and thought is modeled as probabilistic inference over the causes of what a person observes \citep{tenenbaum2011grow}.
People infer the causal structure behind their observations and revise it as evidence arrives \citep{griffiths2005structure,gopnik2004theory}, and a reader keeps a model of the situation that a text describes, including the causal connections between its events, and updates it as the text goes on \citep{trabasso1985causal,zwaan1998situation}.
What a person carries from one observation to the next is thus a distribution over explanations rather than a single one, and human judgments behave as if they were made from a few samples of this distribution \citep{vul2014one,sanborn2016bayesian}.
The next word is then predicted from this distribution, and reasoning is the inference that updates it.

Looped language models write an inductive bias for this inference into the model.
Before each token, they apply one block of layers to the latent state several times \citep{dehghani2019universal,zhu2025scaling}, so that the state converges before the next token is decoded, in the hope of better reasoning \citep{geiping2025scaling,prairie2026parcae}.
These models are effective, matching Transformers of up to twice their size \citep{prairie2026parcae}, but the loop converges to a single state.
It tends to settle in a fixed point, a state that further rounds no longer change, and the next token is decoded from this state \citep{bai2019deep,geiping2025scaling,prairie2026parcae}.
However many rounds the loop runs, a looped language model thus predicts with a point estimate of its latent state, as a standard language model does, rather than with a distribution over it.
We therefore ask whether a looped language model can estimate the distribution of its latent state and predict with it rather than with one point.

Inspired by how people judge from a few samples, we propose polyphase looped language models, which estimate the distribution of the latent state (Figure~\ref{fig:overview}).
Sampling the latent state directly is costly, since each sample needs a run of the loop of its own.
A polyphase model instead parameterizes a neighborhood of the state that its loop has reached.
After the rounds of its loop, it shifts the state by a sinusoidal embedding of a phase and applies the loop block once more, so that a phase sampled uniformly at random gives the latent state a distribution given the context.
The model takes $K$ states from this distribution and predicts with the average of their next-token distributions.
The phase comes from the observation that, when the $K$ states are the last $K$ rounds of one loop, the states of the loop can come to repeat with period $K$ (Appendix~\ref{app:sequential}).
A polyphase model computes the $K$ states side by side in one forward pass and is trained on the negative log-likelihood of this average, without additional techniques to stabilize training.

We pretrain polyphase models from 140M to 1.3B parameters with the data, training tokens and settings of Parcae \citep{prairie2026parcae}.
At every size, they reach a lower validation loss, a higher accuracy on LAMBADA \citep{paperno2016lambada} and a higher CORE score \citep{li2024datacomp} than Parcae.
Their training remains stable without the techniques that prior looped language models use to stabilize it \citep{geiping2025scaling,prairie2026parcae}.
A model without phases, which is trained in the same way and decodes one state, is comparable to Parcae.
The looped models that we train at 370M to decode the fixed point of a module \citep{feinashley2026solve}, the minimum of an energy \citep{ramsauer2021hopfield,dehmamy2026nrgpt} or a belief over the vocabulary \citep{daulbaev2026reasoning} do not improve on Parcae.
Polyphase models reach the final loss of Parcae with fewer training tokens and generate tokens faster.
Directly after pretraining, they score higher than Parcae on ARC-Challenge and ARC-Easy \citep{clark2018think}, HellaSwag \citep{zellers2019hellaswag}, PIQA \citep{bisk2020piqa} and BBH \citep{suzgun2023challenging} at every size.
After the same post-training on math problems with written solutions, they solve more problems of GSM8K \citep{cobbe2021training} and MATH-500 \citep{hendrycks2021math,lightman2024lets} at 370M, 770M and 1.3B.
Our contributions are:
\begin{itemize}[leftmargin=*, topsep=2pt, itemsep=2pt]
\item We recast next-token prediction in looped language models as an expectation over a distribution of the latent state, which the model estimates, rather than as decoding the single state that the loop converges to.
\item We propose polyphase looped language models, which parameterize a neighborhood of the state of the loop with a sinusoidal embedding of a phase, compute $K$ states in this neighborhood side by side in one forward pass, and are trained on the negative log-likelihood of the average of their next-token distributions.
\item We pretrain polyphase models from 140M to 1.3B parameters without the techniques of prior looped language models. Their training remains stable, and they improve on Parcae at every size, reach its final loss with fewer training tokens and generate tokens faster. They also score higher than Parcae on reasoning tasks directly after pretraining and solve more math problems after the same post-training at 370M and above.
\end{itemize}

\section{Related Work}
\label{sec:related-work}

\noindent\textbf{Looped language models.}\quad
Looped language models apply one block of layers repeatedly so that the state converges before the next token is decoded, either by iterating the block for a number of rounds or by solving for the state that is decoded.
Models that iterate the block run it between a prelude and a coda \citep{geiping2025scaling,prairie2026parcae}, with a random number of rounds, backpropagation through the last rounds only and a random initial state, and Parcae constrains the injection of the input so that the state does not explode.
Models that solve for the state decode the fixed point of a module \citep{bai2019deep,feinashley2026solve}, a state reached by descent on an energy \citep{ramsauer2021hopfield,dehmamy2026nrgpt} or a belief over the vocabulary \citep{daulbaev2026reasoning}.
Models that use several rounds average the losses of the rounds \citep{yang2024looped,zhu2025scaling} or, with adaptive halting, decode a weighted average of their states \citep{graves2016adaptive,dehghani2019universal}, and \citet{zhu2025scaling} note that the average of the losses differs from the negative log-likelihood of the marginal prediction.
These models are effective, matching Transformers of up to twice their size \citep{prairie2026parcae}, but each of them predicts the next token from one state, a point estimate of the latent state.
A polyphase model instead estimates the distribution of the latent state and predicts with the average of the next-token distributions of $K$ states.

\noindent\textbf{Sampling, ensembles and mixtures.}\quad
Networks with stochastic hidden units predict with an average over samples of the units \citep{tang2013learning,raiko2015techniques} and are trained on the negative log-likelihood of this average \citep{raiko2015techniques}, and an ensemble predicts with the average of the distributions of its members \citep{lakshminarayanan2017simple,gal2016dropout}.
Within one network, a mixture of softmaxes takes a weighted average of $K$ distributions computed from one state \citep{yang2018breaking}, and networks with several exits or heads are trained on the negative log-likelihood of a weighted average of their predictions \citep{lorenc2026nvium} or add the loss of the average to a loss on each head \citep{galdran2023multi}.
The loss of such an average equals the average loss of the members minus a divergence that measures their disagreement \citep{abe2023pathologies,wood2023unified}, and its gradient weights each member by its share of the probability of the label \citep{jacobs1991adaptive}.
These methods are effective, but each sample of a network or member of an ensemble costs a forward pass of its own.
A polyphase model is trained on the negative log-likelihood of the average and computes its $K$ states in one forward pass of its loop.

\noindent\textbf{Sampling in looped models.}\quad
Recurrent reasoners for puzzles add noise to the loop and sample several trajectories, which they combine by the highest predicted value, the smallest residual or a majority vote \citep{sghaier2026probabilistic,huang2026equilibrium}.
Each trajectory costs a run of the loop, and in a looped language model \citet{geiping2025scaling} report that noise injected at every round did not help.
Closest to our work, \citet{williams2026loop} concurrently run the last round of a looped language model $K$ times in parallel from the state and from $K-1$ learned offsets of it, mix the $K$ predictions with a learned gate and keep a separate loss on every earlier round.
Unlike them, a polyphase model takes its $K$ states from a distribution of the latent state, averages their next-token distributions with equal weights and is trained on this average alone.

\section{Polyphase Looped Language Models}
\label{sec:method}

In this section, we set up next-token prediction with a latent state, in which standard and looped language models predict with a point estimate of this state (Section~\ref{sec:point-estimate}).
We then parameterize a neighborhood of the state of the loop with a phase, which gives the latent state a distribution, and approximate the expectation over this distribution with $K$ states (Section~\ref{sec:k-states}).
A polyphase model computes these states in one forward pass of its loop (Section~\ref{sec:computing}).

\subsection{Problem setup: next-token prediction with a latent state}
\label{sec:point-estimate}

A language model reads the tokens $x$ and predicts the next token $y$.
It infers a latent state $h$ from $x$ and decodes this state into a next-token distribution $p(y \mid h, x)$, so what the model infers from the context, including the causal chain behind it, is carried by $h$.
If the latent state follows a distribution $p(h \mid x)$, the prediction is the expectation of the decoded distribution, and training minimizes its negative log-likelihood:
\begin{equation}
p(y \mid x) = \E_{h \sim p(h \mid x)} \big[ p(y \mid h, x) \big], \qquad \mathcal{L} = -\log p(y \mid x).
\label{eq:prediction}
\end{equation}
This is the marginal likelihood of a latent-variable model.

A standard language model infers $h$ in one forward pass through its layers and decodes it.
Its $p(h \mid x)$ is a single point at this state, so $\mathcal{L}$ is the cross-entropy of the distribution decoded from it (Appendix~\ref{app:identity}), and the model predicts with a point estimate of $h$.
Any reasoning in this state has to be learned from the pretraining data or added by post-training \citep{zelikman2022star,guo2025deepseek}.

A looped language model adds an inductive bias for this inference to the Transformer \citep{dehghani2019universal,geiping2025scaling,prairie2026parcae}.
A prelude maps $x$ to embeddings $e$, and a loop block $F$ updates the state for $R$ rounds, starting from an initial state $h^{(0)}$:
\begin{equation}
h^{(r)} = F\big(h^{(r-1)}, e\big), \qquad r = 1, \dots, R,
\label{eq:loop}
\end{equation}
after which a coda decodes $h^{(R)}$.
The loop refines the state round by round toward a point that predicts the next token better than one pass, so that the model can reason in its latent state before it predicts.
This point is a fixed point of the loop, a state that further rounds no longer change \citep{geiping2025scaling,prairie2026parcae}, which deep equilibrium models solve for directly \citep{bai2019deep}.
To make it the same however many rounds the loop runs and wherever it starts, these models sample the number of rounds and the initial state at random in training \citep{geiping2025scaling,prairie2026parcae}.
A looped language model thus refines its point estimate of $h$, but it still predicts with one point.

We instead estimate $p(h \mid x)$ as a distribution and predict with the expectation of Equation~(\ref{eq:prediction}).
A polyphase looped language model keeps the loop and approximates this expectation with $K$ states that it computes in one forward pass.

\subsection{Approximating the expectation with \texorpdfstring{$K$}{K} states}
\label{sec:k-states}

Predicting with the expectation of Equation~(\ref{eq:prediction}) requires a distribution of the latent state.
The direct way to obtain one is to add noise to the state and run the loop once for each sample \citep{sghaier2026probabilistic,huang2026equilibrium}, which is costly, since $K$ samples need $K$ runs of the loop.
In a single run of the loop, a looped language model with noise added to its initial state is also trained to converge to the same point estimate from every start (Appendix~\ref{app:identity}).
We therefore replace the noise by a learned embedding of a phase and parameterize a neighborhood of the state that the loop has reached, so that all $K$ states share the rounds of the loop.
After the $R$ rounds, a polyphase model shifts the state in a direction set by a phase $\phi$ and applies the loop block once more:
\begin{equation}
h(\phi) = F\big(h^{(R)} + d(\phi),\, e\big), \qquad d(\phi) = \mathrm{rms}\big(h^{(R)}\big) \big(a \cos\phi + b \sin\phi\big), \qquad \phi \sim \mathrm{Uniform}[0, 2\pi),
\label{eq:states}
\end{equation}
where $a$ and $b$ are two learned vectors shared by all positions, and $\mathrm{rms}(h^{(R)})$, the root mean square of the coordinates of $h^{(R)}$ at a position, keeps the shift in proportion to the state.
The shift $d(\phi)$ is a sinusoidal embedding of the phase, in the spirit of positional encodings \citep{vaswani2017attention}.
The phase comes from the observation that, when the $K$ states are the last $K$ rounds of one loop, the states of the loop can come to repeat with period $K$ (Appendix~\ref{app:sequential}).
As the phase runs over $[0, 2\pi)$, the shifted state runs over an ellipse around $h^{(R)}$, which parameterizes a neighborhood of $h^{(R)}$, and $p(h \mid x)$ is the distribution of $h(\phi)$ when the phase is uniform.

The expectation of Equation~(\ref{eq:prediction}) is then an integral over the phase, which has no closed form.
We approximate it with $K$ equally spaced phases:
\begin{align}
p(y \mid x) &= \E_{h \sim p(h \mid x)} \big[ p(y \mid h, x) \big] = \E_{\phi \sim \mathrm{Uniform}[0, 2\pi)} \big[ p\big(y \mid h(\phi), x\big) \big] \nonumber \\
&= \frac{1}{2\pi} \int_0^{2\pi} p\big(y \mid h(\phi), x\big)\, d\phi \nonumber \\
&\approx \frac{1}{K} \sum_{k=1}^{K} p\big(y \mid h(\phi_k), x\big), \qquad \phi_k = \phi_0 + \frac{2\pi k}{K}.
\label{eq:average}
\end{align}
In training, $\phi_0$ is sampled uniformly from $[0, 2\pi)$ for each sequence, so that each $h_k = h(\phi_k)$ is distributed as $p(h \mid x)$.
At evaluation $\phi_0 = 0$, so with $K = 4$ the four shifts are $a$, $b$, $-a$ and $-b$, each times $\mathrm{rms}(h^{(R)})$.
We call $\phi_k$ the phase of state $k$, and polyphase models take their name from these $K$ phases.
The model is trained on the negative log-likelihood of this approximation:
\begin{equation}
\mathcal{L} = -\log \frac{1}{K} \sum_{k=1}^{K} p(y \mid h_k, x).
\label{eq:loss}
\end{equation}

A looped language model trains its one state on its own cross-entropy.
Training each of the $K$ states in this way would minimize the right side of
\begin{equation}
\mathcal{L} \;\leq\; \frac{1}{K} \sum_{k=1}^{K} \big[ -\log p(y \mid h_k, x) \big],
\label{eq:jensen-k}
\end{equation}
which holds by Jensen's inequality, with equality only when the $K$ states give the next token the same probability.
For a given average prediction, the right side exceeds $\mathcal{L}$ by a divergence that is zero only when all $K$ states make the same prediction (Appendix~\ref{app:identity}), so minimizing it pulls them to one point, as in Section~\ref{sec:point-estimate}, and the states of a model that we train in this way stop differing (Appendix~\ref{app:sequential}).
Our loss is lower than the right side whenever the states disagree, so it does not pull them to one point.
Its gradient trains each state on the next token in proportion to the share of this state in the probability of the token, $w_k = p(y \mid h_k, x) / \sum_{j} p(y \mid h_j, x)$ (Appendix~\ref{app:identity}).
A state that already predicts a token better than the others is thus trained most on that token, and the $K$ states are trained toward different predictions.

\subsection{Computing the \texorpdfstring{$K$}{K} states in one forward pass}
\label{sec:computing}

\begin{figure}[t]
\centering
\includegraphics{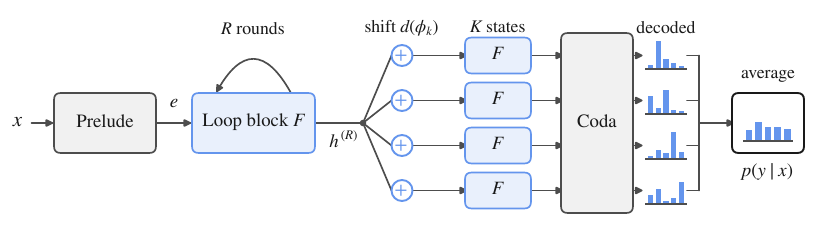}
\caption{The architecture of a polyphase looped language model. The prelude maps the tokens $x$ to embeddings $e$, and the loop block $F$ runs $R$ rounds. The state $h^{(R)}$ is copied $K$ times, and each copy is shifted by $d(\phi_k)$ of Equation~(\ref{eq:states}), with the $K$ phases $\phi_k$ equally spaced, and goes through one more round of the same loop block $F$, which gives the $K$ states. The coda decodes each state into a next-token distribution, and the prediction $p(y \mid x)$ is the average of the $K$ distributions.}
\label{fig:architecture}
\end{figure}

The $K$ states of a polyphase model share the first $R$ rounds and differ only in the last round, so they run side by side as one batch (Figure~\ref{fig:architecture}).
We write $(R, K, P)$ for a model that runs $R$ rounds and then computes $K$ states with $P$ rounds each, adding the shift $d(\phi_k)$ before each of these rounds, so that Equation~(\ref{eq:states}) is the shape $(R, K, 1)$.
A token waits for $R + P$ rounds, while $R + KP$ rounds and $K$ passes of the coda are computed in total, against $K(R + P)$ rounds when each sample has a run of the loop of its own.

We train a polyphase model with a fixed number of rounds, backpropagation through every round and a zero initial state, and the state and the embeddings enter each round through a learned linear map.
It thus uses none of the techniques of Parcae (Table~\ref{tab:techniques} in Appendix~\ref{app:setup}), and its only random quantity in training is the phase offset $\phi_0$.
Section~\ref{sec:pretraining} tests whether $K$ states improve the prediction over one state and whether training remains stable without the techniques, and Section~\ref{sec:reasoning} tests whether polyphase models score higher on reasoning tasks.

\section{Pretraining and Scaling}
\label{sec:pretraining}

In this section, we ask (i) whether a looped language model that predicts with $K$ states improves on one that decodes one state, with equal parameters and training tokens at every size from 140M to 1.3B, (ii) whether the gain comes from the $K$ states, (iii) whether looped models that solve for the one state they decode also improve on Parcae, (iv) whether the training of a polyphase model remains stable without the techniques of Parcae and how many training tokens it needs, and (v) how fast a polyphase model generates tokens.

\subsection{Experimental setup}
\label{sec:setup}

\noindent\textbf{Models.}\quad
All models follow the architecture and the training recipe of Parcae \citep{prairie2026parcae} at its four sizes.
A prelude, a loop block and a coda hold a third of the layers each, with 2, 4, 6 and 8 layers per part at 140M, 370M, 770M and 1.3B parameters, and the models are pretrained on FineWeb-Edu \citep{penedo2024fineweb} for 11.2B, 29.6B, 57.7B and 104B tokens.
Tokenizer, optimizer, schedule and batch size are those of Parcae at each size, and no setting is tuned for our models.
The polyphase model has the shape $(4, 4, 1)$ at all four sizes, that is, 4 rounds and then $K = 4$ states with one more round each, and is trained as described in Section~\ref{sec:computing}.
We refer to Appendix~\ref{app:setup} for the settings.

\noindent\textbf{Baselines.}\quad
Parcae \citep{prairie2026parcae} runs 8 rounds, decodes the last state and is trained with its techniques.
We train it with its released code and recipe at each size (Appendix~\ref{app:pipeline}).
The model without phases runs the 4 rounds of the polyphase model, decodes the last state and is trained as the polyphase model is.
This baseline tests whether the gain comes from training without the techniques of Parcae rather than from the $K$ states.
The polyphase model computes more layer applications per token than Parcae, 52 against 40 at 370M, so at 370M we also train Parcae with 11 rounds, which computes 52.
This baseline tests whether the gain comes from the added computation.
Also at 370M, we compare with a Transformer of 12 blocks and with three looped models that solve for the state they decode.
The Attractor model solves for the fixed point of a module on top of a backbone with Anderson acceleration and trains through it with an implicit gradient \citep{feinashley2026solve}.
The Hopfield energy model replaces the loop block of Parcae by a block whose round is a descent step on a Hopfield energy \citep{ramsauer2021hopfield,dehmamy2026nrgpt,xu2026revisiting}, run until the energy stops decreasing.
The belief model iterates a probability vector over the vocabulary through the loop block and the coda toward a fixed point on the simplex \citep{daulbaev2026reasoning}.
We also solve for the fixed point of the round of Parcae by descent on $\|h - F(h)\|^2$ \citep{hurault2022gradient}, once with a one-step implicit gradient and once with backpropagation through four descent steps \citep{gladstone2025energy}.

\noindent\textbf{Evaluation.}\quad
We report the validation loss on held-out text of FineWeb-Edu, the accuracy on LAMBADA \citep{paperno2016lambada}, whose target word can be predicted only from the whole passage, and, following Parcae, the CORE score of DCLM \citep{li2024datacomp}, the mean centered accuracy over 22 tasks.
For cost, we count the layer applications per token, measure the latency of a generated token for one sequence on one GPU, and record the share of the training tokens after which a model reaches the final validation loss of Parcae.
Each model is trained once, with seed 42, and at 370M we train Parcae and the polyphase model a second time, with seed 43.
We refer to Appendix~\ref{app:results} for the perplexity on LAMBADA, CORE-Extended and the mean accuracy over eight multiple-choice tasks.

\subsection{Results and discussions}
\label{sec:pretraining-results}

\begin{figure}[t]
\centering
\includegraphics[width=\textwidth]{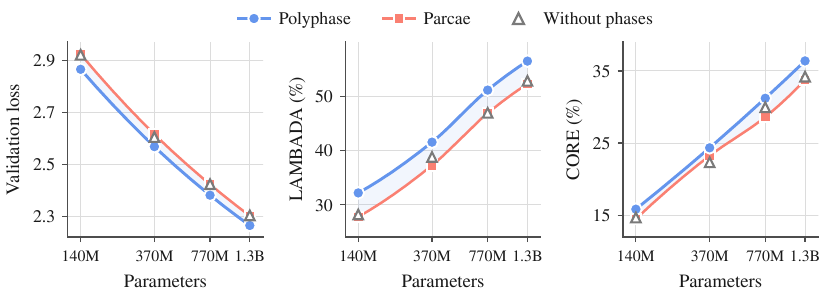}
\caption{Validation loss, LAMBADA accuracy and CORE of Parcae, the model without phases and the polyphase model at four sizes, with the same parameters and training tokens at each size. Table~\ref{tab:main} in Appendix~\ref{app:results} gives the numbers.}
\label{fig:scaling}
\end{figure}

\noindent\textbf{The polyphase model improves on Parcae at every size.}\quad
Figure~\ref{fig:scaling} shows that the polyphase model has a lower validation loss and a higher LAMBADA accuracy and CORE than Parcae at every size, with the same parameters and training tokens.
Its validation loss is lower by 0.058 at 140M and by 0.037 at 1.3B, its LAMBADA accuracy is higher by 4.2 to 4.4 points at every size, and its CORE is higher by 1.1 to 2.7 points.
By interpolation of its curve in Figure~\ref{fig:scaling}, Parcae reaches the validation loss of the polyphase model at 140M, 370M and 770M with about 1.2 times the parameters.
The polyphase model is also ahead on the perplexity on LAMBADA, on CORE-Extended and on the multiple-choice mean at every size (Table~\ref{tab:main} in Appendix~\ref{app:results}).

\noindent\textbf{The gain comes from the $K$ states.}\quad
The model without phases is trained as the polyphase model is and decodes one state.
Figure~\ref{fig:scaling} shows that it is comparable to Parcae, with a validation loss within 0.011 of that of Parcae at every size, while that of the polyphase model is 0.037 to 0.058 lower.
Training without the techniques of Parcae therefore does not explain the gain.
Added computation does not explain it either.
At 370M, Parcae with 11 rounds computes the 52 layer applications per token of the polyphase model and reaches a validation loss of 2.6186, no lower than the 2.6150 of Parcae with 8 rounds, while the polyphase model reaches 2.5676.
A polyphase model with two rounds and then two states, trained with the techniques of Parcae, computes 28 layer applications per token, fewer than the 40 of Parcae, and still reaches 2.5929.
The loss falls further as states are added, to 2.5410 with eight states (Appendix~\ref{app:results}).
Appendix~\ref{app:sequential} gives additional experiments in which the $K$ states are the last $K$ rounds of one loop.

\begin{table}[t]
\centering
\caption{Looped language models at 370M parameters, all trained on the same 29.6B tokens with the same batch, schedule and seed.
Parcae is the model of \citet{prairie2026parcae}, the belief model follows \citet{daulbaev2026reasoning}, the Hopfield energy model follows \citet{ramsauer2021hopfield} and \citet{dehmamy2026nrgpt}, and the Attractor model is that of \citet{feinashley2026solve}.
Rounds is the number of rounds at evaluation, and for the Hopfield energy model and the Attractor model the largest number that the solver may take.
The polyphase model runs 4 rounds and then one more round for each of its 4 states.
Lower is better for the validation loss and the perplexity on LAMBADA, and higher is better for the accuracy on LAMBADA and the multiple-choice mean (MC).}
\label{tab:baselines}
\vspace{3pt}
\fontsize{8.5}{10.2}\selectfont
\renewcommand{\arraystretch}{1.05}
\setlength{\tabcolsep}{6pt}
\begin{tabular}{@{}l l c c cc c@{}}
\toprule
& & & & \multicolumn{2}{c}{\hdr{LAMBADA}} & \\
\cmidrule(lr){5-6}
\hdr{Model} & \hdr{Decoded state} & \hdr{Rounds} & \hdr{Val. loss} & \hdr{Acc.} & \hdr{PPL} & \hdr{MC} \\
\midrule
Transformer, 12 blocks & last layer & -- & 2.678 & 35.8 & 29.34 & 48.4 \\
Parcae & last state & 8 & 2.615 & 37.2 & 26.01 & 50.2 \\
Belief model & fixed point & 24 & 2.643 & 36.5 & 26.86 & 49.4 \\
Hopfield energy model & energy minimum & 32 & 2.764 & 31.8 & 40.01 & 46.4 \\
Attractor model & fixed point & 64 & 2.896 & 29.6 & 62.20 & 44.9 \\
\midrule
\ours Polyphase & 4 states & 4 + 4 & \textbf{2.568} & \textbf{41.5} & \textbf{20.26} & \textbf{50.8} \\
\bottomrule
\end{tabular}
\end{table}

\noindent\textbf{Looped models that decode a fixed point or an energy minimum do not improve on Parcae.}\quad
Table~\ref{tab:baselines} shows that at 370M none of the three looped models that solve for the state they decode improves on Parcae, with the same data and training tokens.
The belief model reaches a validation loss of 2.643, the Hopfield energy model 2.764 and the Attractor model 2.896, against 2.615 for Parcae and 2.568 for the polyphase model.
Three further runs did not train to the end.
Descent toward the fixed point of the round of Parcae diverged with a one-step implicit gradient and broke down with backpropagation through four descent steps, and the Attractor model diverged with the optimizer settings of its release.

\begin{figure}[t]
\centering
\includegraphics[width=\textwidth]{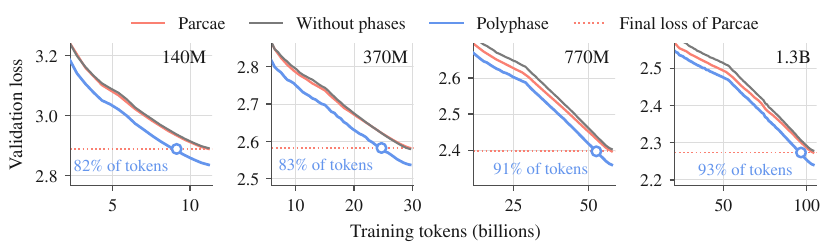}
\caption{Validation loss against training tokens for Parcae, the model without phases and the polyphase model at the four sizes, from 20\% of training on. The dotted line is the final validation loss of Parcae, and the circle marks where the polyphase model reaches it.}
\label{fig:training}
\end{figure}

\noindent\textbf{Training remains stable without the techniques of Parcae and needs fewer tokens.}\quad
The polyphase model is trained without any of the techniques of Parcae.
Figure~\ref{fig:training} shows that its training remains stable at every size.
Its validation loss falls from each validation to the next and is below that of Parcae throughout training, and its training loss has no spikes (Appendix~\ref{app:results}).
It reaches the final validation loss of Parcae after 82\%, 83\%, 91\% and 93\% of the training tokens at 140M, 370M, 770M and 1.3B.
At no size does the model without phases reach it before 98\% of the tokens, so training without the techniques does not explain the earlier arrival.

\noindent\textbf{The polyphase model generates tokens faster than Parcae.}\quad
When the model generates, the $K$ states run as one batch, so a token waits for 28 layer applications at 370M, against 40 for Parcae.
The latency of a generated token on one H200 GPU is 23\% to 27\% lower than that of Parcae at the four sizes, with 9.36 ms against 12.37 ms at 1.3B (Table~\ref{tab:cost} and Figure~\ref{fig:decoding} in Appendix~\ref{app:results}).
Having shown that the $K$ states can be computed in parallel, we ask whether every token requires multiple phases.
As a natural extension of the polyphase model, Appendix~\ref{app:gate} adds a learnable gate that decides at each token whether to compute the $K$ states.
With the gate, the model computes them at 34\% to 55\% of the tokens, takes fewer layer applications per token than Parcae and keeps a lower validation loss than Parcae at every size.

\section{Reasoning and Post-training}
\label{sec:reasoning}

We then ask whether polyphase models score higher than Parcae on reasoning tasks, (i) directly after pretraining and (ii) after the same post-training on math problems with written solutions.

\subsection{Experimental setup}
\label{sec:reasoning-setup}

\noindent\textbf{Reasoning tasks.}\quad
We evaluate Parcae and the polyphase model of Section~\ref{sec:pretraining} at every size on the science and commonsense reasoning tasks ARC-Challenge and ARC-Easy \citep{clark2018think}, HellaSwag \citep{zellers2019hellaswag} and PIQA \citep{bisk2020piqa}, zero-shot, and on BBH with three-shot chain-of-thought prompts over its 27 subtasks \citep{suzgun2023challenging}.
At 370M, we also compare single tasks: five subtasks of BBH and four tasks of CORE, namely the analytical reasoning task LSAT-AR of AGIEval \citep{zhong2024agieval}, the causal reasoning task COPA \citep{roemmele2011choice} and the reading comprehension tasks SQuAD \citep{rajpurkar2016squad} and CoQA \citep{reddy2019coqa}.
This comparison includes the Transformer and the polyphase models with the shapes $(4,4,2)$ and $(4,8,1)$ of Appendix~\ref{app:results}.

\noindent\textbf{Post-training.}\quad
A pretrained model is usually taught to reason by post-training on written chains of reasoning (Section~\ref{sec:introduction}), so we test whether polyphase models are still ahead of Parcae after such post-training.
We post-train Parcae and the polyphase model of every size in three stages, with the same data, steps and batch size for both models.
The first stage extends the context from 2,048 to 8,192 tokens with YaRN \citep{peng2024yarn} on 500M tokens of FineWeb-Edu \citep{penedo2024fineweb}.
The second stage continues training on 1.0B tokens, 70\% of which are math text from FineMath \citep{allal2025smollm2}.
The third stage fine-tunes the model for one epoch on 1M problem-solution pairs of OpenMathInstruct-2 \citep{toshniwal2025openmathinstruct}, with the loss on the solution only.
Each model is post-trained with the loss of its pretraining (Appendix~\ref{app:setup}).
We evaluate the post-trained models zero-shot with greedy decoding on GSM8K \citep{cobbe2021training} and on MATH-500, the 500 test problems of MATH \citep{hendrycks2021math} selected by \citet{lightman2024lets}.

\subsection{Results and discussions}
\label{sec:reasoning-results}

\begin{figure}[t]
\centering
\includegraphics[width=\textwidth]{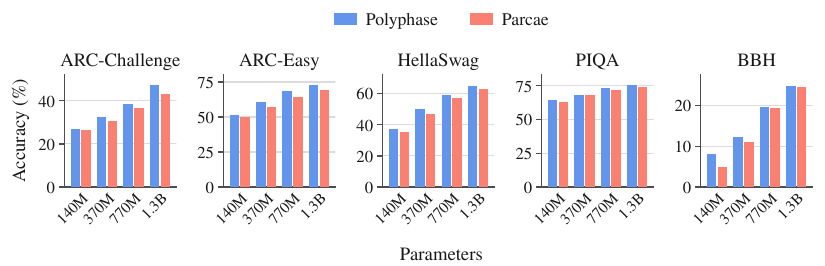}
\caption{Accuracy of Parcae and the polyphase model on five reasoning benchmarks directly after pretraining, at the four sizes 140M, 370M, 770M and 1.3B. Table~\ref{tab:reasoning} in Appendix~\ref{app:results} gives the numbers.}
\label{fig:reasoning}
\end{figure}

\noindent\textbf{Polyphase models score higher than Parcae on reasoning tasks directly after pretraining.}\quad
Figure~\ref{fig:reasoning} shows that the polyphase model is above Parcae on ARC-Challenge, ARC-Easy, HellaSwag, PIQA and BBH at every size.
The gain on ARC-Challenge grows with the size of the model, from 0.85 points at 140M to 4.44 points at 1.3B (47.53 against 43.09), and the gain on ARC-Easy is 3.4 to 4.8 points from 370M on.
On BBH, the gain is largest at 140M, with 8.19 against 4.81.
We refer to Table~\ref{tab:reasoning} in Appendix~\ref{app:results} for the accuracies.

\begin{table}[t]
\centering
\caption{Reasoning tasks at 370M, accuracy (\%).
The two polyphase models have the shapes $(4,4,2)$ and $(4,8,1)$.
BBH uses three-shot chain-of-thought prompts, and the four tasks of CORE are few-shot, averaged over three random samples of the examples.
Bold marks the best model of each row.}
\label{tab:reasoning-370m}
\vspace{3pt}
\fontsize{8.5}{10.2}\selectfont
\renewcommand{\arraystretch}{1.05}
\setlength{\tabcolsep}{8pt}
\begin{tabular}{@{}l cc cc@{}}
\toprule
& & & \multicolumn{2}{c}{\hdr{Polyphase}} \\
\cmidrule(l){4-5}
\hdr{Task} & \hdr{Transformer} & \hdr{Parcae} & \hdr{$(4,4,2)$} & \hdr{$(4,8,1)$} \\
\midrule
BBH, all 27 subtasks & 5.07 & 11.32 & \textbf{15.36} & 12.26 \\
\quad Causal judgement & 26.7 & 32.6 & \textbf{44.4} & 42.2 \\
\quad Disambiguation & 2.8 & 20.4 & \textbf{34.0} & 32.0 \\
\quad Temporal sequences & 0.0 & 1.6 & \textbf{15.2} & 12.4 \\
\quad Tracking shuffled objects, 3 & 0.8 & 1.6 & \textbf{13.2} & 5.6 \\
\quad Web of lies & 0.0 & 0.0 & \textbf{48.8} & 41.6 \\
\midrule
LSAT-AR \citep{zhong2024agieval} & 22.61 & 23.77 & \textbf{27.10} & 25.07 \\
COPA \citep{roemmele2011choice} & 61.00 & 66.33 & \textbf{68.00} & \textbf{68.00} \\
SQuAD \citep{rajpurkar2016squad} & 21.58 & 25.70 & \textbf{34.32} & 27.57 \\
CoQA \citep{reddy2019coqa} & 19.52 & 20.88 & \textbf{26.32} & 24.59 \\
\bottomrule
\end{tabular}
\end{table}

\noindent\textbf{At 370M, polyphase models answer BBH tasks on which Parcae and the Transformer score near zero.}\quad
Table~\ref{tab:reasoning-370m} shows that at 370M the polyphase models with the shapes $(4,4,2)$ and $(4,8,1)$ reach 15.36 and 12.26 on BBH, against 11.32 for Parcae and 5.07 for the Transformer.
On web of lies, which asks for the truth value at the end of a chain of statements about who lies, they answer 48.8\% and 41.6\% of the questions correctly, while Parcae and the Transformer answer none.
On temporal sequences and on tracking three shuffled objects, which require following a sequence of events, they rise from at most 1.6\% to between 5.6\% and 15.2\%.
They are also ahead on analytical reasoning (LSAT-AR, 27.10 and 25.07 against 23.77), causal reasoning (COPA) and reading comprehension (SQuAD, 34.32 and 27.57 against 25.70, and CoQA).

\begin{figure}[t]
\centering
\includegraphics[width=\textwidth]{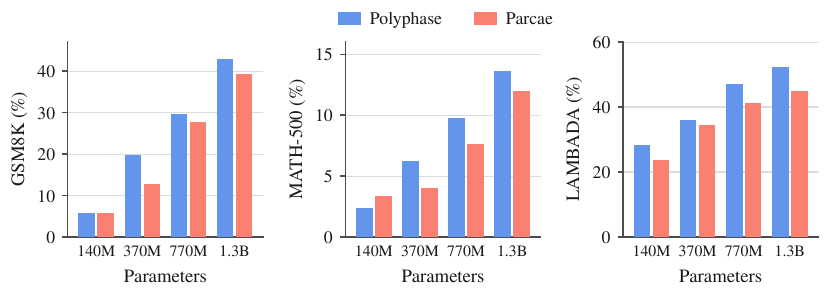}
\caption{Parcae and the polyphase model after the same post-training, at four sizes: share of the problems of GSM8K and of MATH-500 that each model solves, and LAMBADA accuracy. Table~\ref{tab:posttraining} in Appendix~\ref{app:results} gives the numbers.}
\label{fig:posttraining}
\end{figure}

\noindent\textbf{After the same post-training, polyphase models solve more math problems than Parcae.}\quad
Figure~\ref{fig:posttraining} shows that at 370M, 770M and 1.3B the polyphase model solves more problems of GSM8K and of MATH-500 than Parcae after the three stages.
On GSM8K, it solves 19.7\% of the problems against 12.7\% for Parcae at 370M and 42.8\% against 39.4\% at 1.3B.
On MATH-500, it is 1.6 to 2.2 points above Parcae at the three sizes, with 13.6\% against 12.0\% at 1.3B.
The polyphase model also keeps the higher LAMBADA accuracy after post-training at every size, with 52.3\% against 45.0\% at 1.3B (Table~\ref{tab:posttraining} in Appendix~\ref{app:results}).

\section{Conclusion}
\label{sec:conclusion}

We asked whether a looped language model can estimate the distribution of its latent state and predict with it rather than with one point.
A looped language model uses looping as an inductive bias for the inference of its latent state, and the state that its loop converges to is a point estimate, as the state of a standard language model is.
Inspired by how people judge from a few samples, a polyphase looped language model estimates the distribution of the latent state.
Sampling the latent state directly would take a run of the loop for each sample, so the model parameterizes a neighborhood of the state that its loop has reached with a sinusoidal embedding of a phase, computes $K$ states in this neighborhood side by side in one forward pass, and is trained on the negative log-likelihood of the average of their next-token distributions.
From 140M to 1.3B parameters, polyphase models reach a lower validation loss and a higher LAMBADA accuracy and CORE than Parcae with the same parameters and training tokens, and their training remains stable without the techniques of prior looped language models.
A model without phases, which decodes one state under the same training, is comparable to Parcae.
At 370M, looped models that decode the fixed point of a module, the minimum of an energy or a belief over the vocabulary do not improve on Parcae.
Polyphase models reach the final loss of Parcae with fewer training tokens and generate tokens faster.
Directly after pretraining, they score higher than Parcae on ARC-Challenge, ARC-Easy, HellaSwag, PIQA and BBH at every size.
After the same post-training on math problems, they solve more problems of GSM8K and MATH-500 at 370M and above.

\bibliography{references}
\bibliographystyle{iclr2027_conference}

\appendix
\suppressfloats[t]
\section{Derivations}
\label{app:identity}

\paragraph{A single state gives the cross-entropy.}
A language model that computes one state $h^{(R)}$ from $x$ has $p(h \mid x) = \delta(h - h^{(R)})$.
An expectation under a single point is the value at that point, so Equation~(\ref{eq:prediction}) gives
\[
p(y \mid x) = p\big(y \mid h^{(R)}, x\big), \qquad \mathcal{L} = -\log p\big(y \mid h^{(R)}, x\big),
\]
the cross-entropy of the distribution decoded from $h^{(R)}$.

\paragraph{An average of cross-entropies and the cross-entropy of an average.}
Let $p(h \mid x)$ denote any distribution of the decoded state, such as its distribution over a random number of rounds (Appendix~\ref{app:sequential}), over noise added to the state or over the phase, and let $p(h \mid x, y) = p(h \mid x)\, p(y \mid h, x) / p(y \mid x)$ denote the posterior of the state given the next token, with $p(y \mid x)$ the prediction of Equation~(\ref{eq:prediction}).
By the definition of the Kullback-Leibler divergence,
\begin{align}
\mathrm{KL}\big( p(h \mid x) \,\|\, p(h \mid x, y) \big)
&= \E_{h \sim p(h \mid x)} \Big[ \log \frac{p(h \mid x)}{p(h \mid x, y)} \Big]
= \E_{h \sim p(h \mid x)} \Big[ \log \frac{p(y \mid x)}{p(y \mid h, x)} \Big] \nonumber \\
&= \log p(y \mid x) - \E_{h \sim p(h \mid x)} \big[ \log p(y \mid h, x) \big], \nonumber
\end{align}
so that the cross-entropy averaged over the states is
\begin{equation}
\E_{h \sim p(h \mid x)} \big[ -\log p(y \mid h, x) \big] = -\log p(y \mid x) + \mathrm{KL}\big( p(h \mid x) \,\|\, p(h \mid x, y) \big).
\label{eq:identity}
\end{equation}
The divergence is zero only when every state gives the next token the same probability, \mbox{$p(y \mid h, x) = p(y \mid x)$}.

\paragraph{The gradient of Equation~(\ref{eq:loss}).}
Let $\theta$ denote the parameters of the model.
Since $\mathcal{L} = \log K - \log \sum_{k} p(y \mid h_k, x)$ and $\nabla_\theta\, p(y \mid h_k, x) = p(y \mid h_k, x)\, \nabla_\theta \log p(y \mid h_k, x)$,
\begin{align}
\nabla_\theta \mathcal{L}
&= -\frac{\sum_{k} \nabla_\theta\, p(y \mid h_k, x)}{\sum_{j} p(y \mid h_j, x)}
= \sum_{k} w_k\, \nabla_\theta \big[ -\log p(y \mid h_k, x) \big],
\qquad w_k = \frac{p(y \mid h_k, x)}{\sum_{j} p(y \mid h_j, x)},
\label{eq:gradient}
\end{align}
where $w_k$ is the posterior probability of state $k$ given the next token when the $K$ states are equally likely a priori.

\section{Experimental Details}
\label{app:setup}

\begin{table}[t]
\centering
\caption{Models at the four sizes. Layer applications per token count the prelude, every round of the loop block and every pass of the coda.}
\label{tab:settings}
\vspace{3pt}
\fontsize{8.5}{10.2}\selectfont
\renewcommand{\arraystretch}{1.05}
\setlength{\tabcolsep}{7pt}
\begin{tabular}{@{}l cccc@{}}
\toprule
& \hdr{140M} & \hdr{370M} & \hdr{770M} & \hdr{1.3B} \\
\midrule
Layers in prelude / loop block / coda & 2 / 2 / 2 & 4 / 4 / 4 & 6 / 6 / 6 & 8 / 8 / 8 \\
Training tokens & 11.2B & 29.6B & 57.7B & 104B \\
\midrule
\tabgroupwide{5}{Layer applications per token}
Parcae, 8 rounds & 20 & 40 & 60 & 80 \\
Without phases, 4 rounds & 12 & 24 & 36 & 48 \\
Polyphase, 4 rounds and then 4 states & 26 & 52 & 78 & 104 \\
\bottomrule
\end{tabular}
\end{table}

\begin{table}[t]
\centering
\caption{The techniques of Parcae, which the polyphase models and the model without phases do not use. The injection is the way in which the state and the embeddings enter a round.}
\label{tab:techniques}
\vspace{3pt}
\fontsize{8.5}{10.2}\selectfont
\renewcommand{\arraystretch}{1.05}
\setlength{\tabcolsep}{7pt}
\begin{tabular}{@{}l ll@{}}
\toprule
& \hdr{Parcae} & \hdr{Polyphase models and the model without phases} \\
\midrule
Number of rounds & sampled for each sequence & fixed \\
Backpropagation & through the last rounds only & through every round \\
Injection of the input & through a negative diagonal matrix & through a learned linear map \\
Initial state & random & zero \\
\bottomrule
\end{tabular}
\end{table}

Table~\ref{tab:settings} lists the models at the four sizes, and Table~\ref{tab:techniques} the techniques of Parcae that our models do not use.
Data, tokenizer, optimizer, schedule, batch size and seed are the same for Parcae and for our models at each size.
At 140M and 370M, the batch is 1,024 sequences of 2,048 tokens, the learning rate is 0.008 for all parameters and the warmup is 250 steps.
At 770M and 1.3B, the batch is 256 sequences, the learning rate is 0.006 for the parameters trained with AdamW and 0.008 for those trained with Muon, and there is no warmup.

\noindent\textbf{Layer applications per token.}\quad
We count every application of a layer to a token.
At 370M, Parcae applies the 4 layers of its prelude, 8 rounds of the 4 layers of its loop block and the 4 layers of its coda, 40 in total.
The polyphase model applies the prelude, 4 rounds of the loop block and, for each of its 4 states, one more round and one pass of the coda, 52 in total.
Since the 4 states run as one batch, 28 of these run one after another.

\noindent\textbf{Evaluation.}\quad
Each model is evaluated with the number of rounds it was trained with.
The multiple-choice tasks are ARC-Easy and ARC-Challenge \citep{clark2018think}, HellaSwag \citep{zellers2019hellaswag}, MMLU \citep{hendrycks2021measuring}, OpenBookQA \citep{mihaylov2018can}, PIQA \citep{bisk2020piqa}, SciQ \citep{welbl2017crowdsourcing} and WinoGrande \citep{sakaguchi2020winogrande}, zero-shot and scored with the evaluation harness of \citet{biderman2024lessons}, with the length-normalized accuracy where the harness reports it.
CORE is the mean centered accuracy over the 22 CORE tasks of DCLM \citep{li2024datacomp}, and CORE-Extended is that over the 46 of the 53 tasks of DCLM that Parcae evaluates \citep{prairie2026parcae}.
Both are computed for every model without the special token that the evaluation code prepends to each prompt, which does not occur in the training data.
The validation loss during training (Figures~\ref{fig:training} and~\ref{fig:techniques}) is the one that the training script logs on its validation batches, and the validation loss of the tables is computed after training.
The latency of a generated token is measured with a prompt of 64 tokens followed by 128 generated tokens, on one idle H200 GPU unless stated otherwise.
Table~\ref{tab:reasoning-370m} uses an earlier version of the evaluation code, in which Parcae scores 11.32 on BBH against 11.09 in Table~\ref{tab:reasoning}.

\begin{table}[t]
\centering
\caption{The three post-training stages, the same for every model and size.
Each step has 64 sequences, of 8,192 tokens in the first two stages and of 4,096 tokens in the third, and half of the data of the first stage comes from documents of 4,096 tokens or more.
The learning rate is given as a fraction of the learning rates of the same model in pretraining.}
\label{tab:posttrain-setup}
\vspace{3pt}
\fontsize{8.5}{10.2}\selectfont
\renewcommand{\arraystretch}{1.05}
\setlength{\tabcolsep}{5pt}
\begin{tabular}{@{}l l c c c@{}}
\toprule
\hdr{Stage} & \hdr{Data} & \hdr{Tokens} & \hdr{Steps} & \hdr{Learning rate} \\
\midrule
Context from 2,048 to 8,192 & FineWeb-Edu & 500M & 954 & 1/16 \\
Math text & 70\% FineMath, 30\% FineWeb-Edu & 1.0B & 1,907 & 1/16 \\
Fine-tuning & OpenMathInstruct-2, 1M problem-solution pairs & 556M & 2,121 & 3/80 \\
\bottomrule
\end{tabular}
\end{table}

\noindent\textbf{Post-training.}\quad
Table~\ref{tab:posttrain-setup} lists the three stages of Section~\ref{sec:reasoning-setup}.
The data, the steps and the batch are the same for every model, and each learning rate is the stated fraction of the learning rates of the model in pretraining, with a linear warmup and a linear decay to zero over the last 30\% of the steps.
Each model is trained as in pretraining: Parcae with a random number of rounds of mean 8 and backpropagation through the last 4, and the polyphase model on the loss of Equation~(\ref{eq:loss}) with its 4 rounds.
In the third stage, an example is a problem, its solution and the end-of-text token in the template ``Problem: \dots\ Solution: \dots'', and the loss is taken on the solution.
For GSM8K and MATH-500, the model continues the same template without examples and generates up to 1,024 tokens with greedy decoding.
Its answer is the content of the last box in the generation, compared with the reference as a number on GSM8K and for mathematical equivalence on MATH-500.
Each model is post-trained once.

\section{Additional Results}
\label{app:results}

\begin{table}[t]
\centering
\caption{Parcae, the model without phases and the polyphase model at four sizes, the numbers of Figure~\ref{fig:scaling} with three more measures.
At each size, all models have the same parameters and training tokens.
Layers is the number of layer applications per token.
LAMBADA is given as accuracy (\%) and perplexity (PPL), CORE and CORE-Extended in percent, and MC is the mean accuracy (\%) over eight zero-shot multiple-choice tasks.
Bold marks the best model of each size.}
\label{tab:main}
\vspace{3pt}
\fontsize{8.5}{10.2}\selectfont
\renewcommand{\arraystretch}{1.05}
\setlength{\tabcolsep}{5.5pt}
\begin{tabular}{@{}l c c cc cc c@{}}
\toprule
& & & \multicolumn{2}{c}{\hdr{LAMBADA}} & & & \\
\cmidrule(lr){4-5}
\hdr{Model} & \hdr{Layers} & \hdr{Val. loss $\downarrow$} & \hdr{Acc. $\uparrow$} & \hdr{PPL $\downarrow$} & \hdr{CORE $\uparrow$} & \hdr{CORE-Ext. $\uparrow$} & \hdr{MC $\uparrow$} \\
\midrule
\tabgroupwide{8}{140M parameters, 11.2B tokens}
Parcae & 20 & 2.9232 & 27.73 & 69.85 & 14.50 & 9.82 & 44.62 \\
Without phases & 12 & 2.9208 & 28.16 & 67.41 & 14.70 & 10.28 & 44.03 \\
\ours Polyphase & 26 & \textbf{2.8650} & \textbf{32.14} & \textbf{45.29} & \textbf{15.85} & \textbf{11.28} & \textbf{45.85} \\
\midrule
\tabgroupwide{8}{370M parameters, 29.6B tokens}
Parcae & 40 & 2.6150 & 37.22 & 26.01 & 23.25 & 14.71 & 50.16 \\
Without phases & 24 & 2.6045 & 38.77 & 24.29 & 22.34 & 14.64 & 50.24 \\
\ours Polyphase & 52 & \textbf{2.5676} & \textbf{41.51} & \textbf{20.26} & \textbf{24.35} & \textbf{14.86} & \textbf{50.78} \\
\midrule
\tabgroupwide{8}{770M parameters, 57.7B tokens}
Parcae & 60 & 2.4223 & 46.87 & 13.52 & 28.61 & 17.06 & 54.96 \\
Without phases & 36 & 2.4232 & 46.92 & 13.73 & 29.96 & 18.22 & 54.47 \\
\ours Polyphase & 78 & \textbf{2.3807} & \textbf{51.12} & \textbf{10.86} & \textbf{31.21} & \textbf{19.08} & \textbf{56.59} \\
\midrule
\tabgroupwide{8}{1.3B parameters, 104B tokens}
Parcae & 80 & 2.3014 & 52.28 & 9.76 & 33.72 & 20.98 & 58.48 \\
Without phases & 48 & 2.3028 & 52.82 & 9.84 & 34.20 & 20.88 & 58.33 \\
\ours Polyphase & 104 & \textbf{2.2643} & \textbf{56.47} & \textbf{8.07} & \textbf{36.38} & \textbf{22.27} & \textbf{60.26} \\
\bottomrule
\end{tabular}
\end{table}

\noindent\textbf{All measures at four sizes.}\quad
Table~\ref{tab:main} gives the numbers of Figure~\ref{fig:scaling} together with the perplexity on LAMBADA, CORE-Extended and the multiple-choice mean, and Table~\ref{tab:multiple-choice} the eight multiple-choice tasks behind this mean.
At 370M, the second seeds give a validation loss of 2.6150 for Parcae and 2.5662 for the polyphase model, and a LAMBADA accuracy of 38.33\% and 42.40\%.
Averaged over the two seeds, CORE is 23.1 for Parcae and 23.9 for the polyphase model, and the multiple-choice mean is 50.4 and 50.9.

\begin{table}[t]
\centering
\caption{Accuracy (\%) on the eight zero-shot multiple-choice tasks, length-normalized where the evaluation harness reports it. Models as in Table~\ref{tab:main}. Bold marks the best model of each size.}
\label{tab:multiple-choice}
\vspace{3pt}
\fontsize{8}{9.6}\selectfont
\renewcommand{\arraystretch}{1.05}
\setlength{\tabcolsep}{3.4pt}
\begin{tabular}{@{}l cccccccc c@{}}
\toprule
\hdr{Model} & \hdr{ARC-Easy} & \hdr{ARC-Chall.} & \hdr{HellaSwag} & \hdr{MMLU} & \hdr{OpenBookQA} & \hdr{PIQA} & \hdr{SciQ} & \hdr{WinoGrande} & \hdr{Mean} \\
\midrule
\tabgroupwide{10}{140M}
Parcae & 50.00 & 26.28 & 35.61 & 23.06 & 33.00 & 63.17 & \textbf{75.80} & 50.04 & 44.62 \\
Without phases & 48.95 & 25.77 & 35.34 & 22.86 & 29.40 & \textbf{64.31} & 73.80 & 51.78 & 44.03 \\
\ours Polyphase & \textbf{51.18} & \textbf{27.13} & \textbf{37.24} & \textbf{25.01} & \textbf{33.40} & 64.15 & 75.60 & \textbf{53.12} & \textbf{45.85} \\
\midrule
\tabgroupwide{10}{370M}
Parcae & 57.20 & 30.72 & 47.05 & \textbf{25.39} & 35.20 & 68.28 & 79.90 & \textbf{57.54} & 50.16 \\
Without phases & 59.93 & 32.00 & 47.39 & 24.45 & \textbf{36.00} & \textbf{69.21} & 78.20 & 54.78 & 50.24 \\
\ours Polyphase & \textbf{60.69} & \textbf{32.59} & \textbf{50.06} & 24.06 & 34.40 & 68.50 & \textbf{81.10} & 54.85 & \textbf{50.78} \\
\midrule
\tabgroupwide{10}{770M}
Parcae & 64.06 & 36.52 & 57.00 & \textbf{25.51} & 40.60 & 72.14 & 84.30 & 59.51 & 54.96 \\
Without phases & 62.50 & 37.71 & 56.87 & 24.92 & 38.00 & 71.76 & 84.50 & 59.51 & 54.47 \\
\ours Polyphase & \textbf{68.86} & \textbf{38.57} & \textbf{59.36} & 25.03 & \textbf{41.40} & \textbf{73.45} & \textbf{86.20} & \textbf{59.83} & \textbf{56.59} \\
\midrule
\tabgroupwide{10}{1.3B}
Parcae & 69.40 & 43.09 & 63.15 & 25.47 & \textbf{44.80} & 74.10 & 87.20 & 60.62 & 58.48 \\
Without phases & 68.81 & 42.58 & 63.40 & \textbf{26.76} & 42.40 & 74.54 & 84.50 & 63.61 & 58.33 \\
\ours Polyphase & \textbf{72.77} & \textbf{47.53} & \textbf{65.18} & 25.32 & 44.00 & \textbf{75.30} & \textbf{87.70} & \textbf{64.33} & \textbf{60.26} \\
\bottomrule
\end{tabular}
\end{table}

\begin{table}[t]
\centering
\caption{Reasoning benchmarks directly after pretraining, accuracy (\%).
ARC-Challenge, ARC-Easy, HellaSwag and PIQA are zero-shot, and BBH uses three-shot chain-of-thought prompts over its 27 subtasks.
Bold marks the best model of each size.}
\label{tab:reasoning}
\vspace{3pt}
\fontsize{8.5}{10.2}\selectfont
\renewcommand{\arraystretch}{1.05}
\setlength{\tabcolsep}{7pt}
\begin{tabular}{@{}l ccccc@{}}
\toprule
\hdr{Model} & \hdr{ARC-Challenge} & \hdr{ARC-Easy} & \hdr{HellaSwag} & \hdr{PIQA} & \hdr{BBH} \\
\midrule
\tabgroupwide{6}{140M}
Parcae & 26.28 & 50.00 & 35.61 & 63.17 & 4.81 \\
\ours Polyphase & \textbf{27.13} & \textbf{51.18} & \textbf{37.24} & \textbf{64.15} & \textbf{8.19} \\
\midrule
\tabgroupwide{6}{370M}
Parcae & 30.72 & 57.20 & 47.05 & 68.28 & 11.09 \\
\ours Polyphase & \textbf{32.59} & \textbf{60.69} & \textbf{50.06} & \textbf{68.50} & \textbf{12.18} \\
\midrule
\tabgroupwide{6}{770M}
Parcae & 36.52 & 64.06 & 57.00 & 72.14 & 19.39 \\
\ours Polyphase & \textbf{38.57} & \textbf{68.86} & \textbf{59.36} & \textbf{73.45} & \textbf{19.72} \\
\midrule
\tabgroupwide{6}{1.3B}
Parcae & 43.09 & 69.40 & 63.15 & 74.10 & 24.52 \\
\ours Polyphase & \textbf{47.53} & \textbf{72.77} & \textbf{65.18} & \textbf{75.30} & \textbf{24.68} \\
\bottomrule
\end{tabular}
\end{table}

\noindent\textbf{Reasoning at four sizes.}\quad
Table~\ref{tab:reasoning} gives the accuracies of Figure~\ref{fig:reasoning}.

\begin{table}[t]
\centering
\caption{Parcae and the polyphase model after the same post-training, the numbers of Figure~\ref{fig:posttraining} with two more measures.
GSM8K and MATH-500 are the share of problems solved (\%), zero-shot with greedy decoding.
Solution loss is the loss on the solutions of held-out problems of OpenMathInstruct-2, and the validation loss is that of Table~\ref{tab:main}, both measured after post-training.
Bold marks the best model of each size.}
\label{tab:posttraining}
\vspace{3pt}
\fontsize{8.5}{10.2}\selectfont
\renewcommand{\arraystretch}{1.05}
\setlength{\tabcolsep}{7pt}
\begin{tabular}{@{}l c c c c c@{}}
\toprule
\hdr{Model} & \hdr{GSM8K $\uparrow$} & \hdr{MATH-500 $\uparrow$} & \hdr{Solution loss $\downarrow$} & \hdr{LAMBADA acc. $\uparrow$} & \hdr{Val. loss $\downarrow$} \\
\midrule
\tabgroupwide{6}{140M parameters}
Parcae & \textbf{5.9} & \textbf{3.4} & 0.540 & 23.68 & 3.652 \\
\ours Polyphase & 5.8 & 2.4 & \textbf{0.513} & \textbf{28.45} & \textbf{3.538} \\
\midrule
\tabgroupwide{6}{370M parameters}
Parcae & 12.7 & 4.0 & 0.463 & 34.33 & 3.053 \\
\ours Polyphase & \textbf{19.7} & \textbf{6.2} & \textbf{0.430} & \textbf{36.13} & \textbf{3.041} \\
\midrule
\tabgroupwide{6}{770M parameters}
Parcae & 27.7 & 7.6 & 0.406 & 41.28 & 2.745 \\
\ours Polyphase & \textbf{29.6} & \textbf{9.8} & \textbf{0.387} & \textbf{47.14} & \textbf{2.634} \\
\midrule
\tabgroupwide{6}{1.3B parameters}
Parcae & 39.4 & 12.0 & 0.372 & 45.04 & 2.580 \\
\ours Polyphase & \textbf{42.8} & \textbf{13.6} & \textbf{0.357} & \textbf{52.26} & \textbf{2.476} \\
\bottomrule
\end{tabular}
\end{table}

\noindent\textbf{Post-training at four sizes.}\quad
Table~\ref{tab:posttraining} gives the numbers of Figure~\ref{fig:posttraining}.
The loss on the solutions of held-out problems is lower for the polyphase model at every size.

\begin{figure}[t]
\centering
\includegraphics[width=\textwidth]{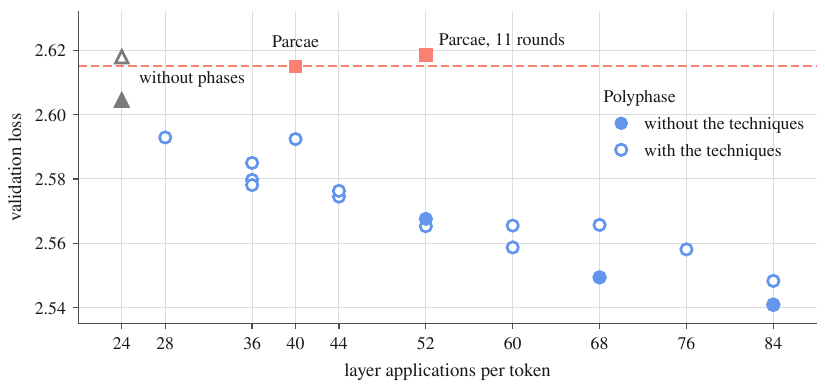}
\caption{Validation loss against the layer applications per token at 370M. Each blue marker is one shape $(R,K,P)$ of the polyphase model, filled when it is trained without the techniques of Parcae and open when it is trained with them. Gray triangles are the model without phases, filled and open in the same way. The dashed line is Parcae with 8 rounds. Table~\ref{tab:shapes} gives every model with its shape.}
\label{fig:shapes}
\end{figure}

\noindent\textbf{Every shape at 370M.}\quad
Figure~\ref{fig:shapes} shows that every shape of the polyphase model that we trained at 370M has a lower validation loss than Parcae, and Table~\ref{tab:shapes} lists the shapes.
Parcae gains nothing from more rounds (2.6186 with 52 layer applications per token against 2.6150 with 40), while the loss of a polyphase model falls as states and rounds per state are added.
With the techniques of Parcae and $R = 4$, the loss falls from 2.5850 with two states to 2.5483 with eight, and from 2.5653 with one round per state to 2.5408 with three.
More rounds before the $K$ states help less, as the loss with four states is 2.5924 after one round, 2.5745 after two, 2.5653 after four and 2.5657 after eight.

\begin{figure}[t]
\centering
\includegraphics[width=\textwidth]{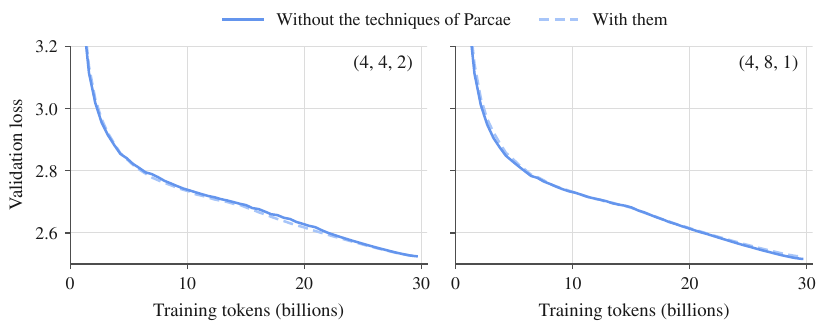}
\caption{Validation loss during the training of the polyphase model at 370M with the shapes $(4,4,2)$ (left) and $(4,8,1)$ (right), trained without the techniques of Parcae and with them.}
\label{fig:techniques}
\end{figure}

\noindent\textbf{Training without the techniques of Parcae.}\quad
In the training logs of the polyphase model at the four sizes, every logged loss is finite, the validation loss falls from each validation to the next, and after the first 5\% of the steps the training loss never rises by more than 0.02 between two consecutive logged values.
At 370M, the three shapes trained both with and without the techniques of Parcae differ by at most 0.0073 in validation loss between the two training recipes.
Figure~\ref{fig:techniques} shows the validation loss during training for two of them, and after the first 5B tokens the two runs stay within 0.014 of each other.

\begin{table}[t]
\centering
\caption{Every shape of the polyphase model at 370M.
The shape $(R,K,P)$ is $R$ rounds and then $K$ states with $P$ rounds each.
Layers is the number of layer applications per token, CORE is in percent and LAMBADA is the accuracy (\%).
The techniques of Parcae are those of Table~\ref{tab:techniques}.
Second seeds give 2.5732 for $(2,4,1)$, 2.5495 for $(4,4,2)$ and 2.5467 for $(4,8,1)$ with the techniques of Parcae, and 2.5662 for $(4,4,1)$ without them.}
\label{tab:shapes}
\vspace{3pt}
\fontsize{8}{9.6}\selectfont
\renewcommand{\arraystretch}{1.0}
\setlength{\tabcolsep}{8pt}
\begin{tabular}{@{}l cccc@{}}
\toprule
\hdr{Model} & \hdr{Layers} & \hdr{Val. loss $\downarrow$} & \hdr{CORE $\uparrow$} & \hdr{LAMBADA acc. $\uparrow$} \\
\midrule
\tabgroupwide{5}{With the techniques of Parcae}
$(2,2,1)$ & 28 & 2.5929 & 22.55 & 39.9 \\
$(2,2,2)$ & 36 & 2.5781 & 24.69 & 41.9 \\
$(2,3,1)$ & 36 & 2.5797 & 21.54 & 40.6 \\
$(4,2,1)$ & 36 & 2.5850 & 23.29 & 41.0 \\
$(1,4,1)$ & 40 & 2.5924 & 23.41 & 39.6 \\
$(2,4,1)$ & 44 & 2.5745 & 24.59 & 41.2 \\
$(4,3,1)$ & 44 & 2.5763 & 22.28 & 40.5 \\
$(4,4,1)$ & 52 & 2.5653 & 23.85 & 41.7 \\
$(2,4,2)$ & 60 & 2.5587 & 24.09 & 41.7 \\
$(2,6,1)$ & 60 & 2.5655 & 23.99 & 40.4 \\
$(4,4,2)$ & 68 & 2.5494 & 24.99 & 42.7 \\
$(8,4,1)$ & 68 & 2.5657 & 24.44 & 41.9 \\
$(2,8,1)$ & 76 & 2.5581 & 23.56 & 40.2 \\
$(4,4,3)$ & 84 & 2.5408 & 25.03 & 43.8 \\
$(4,8,1)$ & 84 & 2.5483 & 24.67 & 41.4 \\
\midrule
\tabgroupwide{5}{Without the techniques of Parcae}
\ours $(4,4,1)$ & 52 & 2.5676 & 24.35 & 41.5 \\
\ours $(4,4,2)$ & 68 & 2.5494 & 24.33 & 41.5 \\
\ours $(4,8,1)$ & 84 & 2.5410 & 25.08 & 41.9 \\
\midrule
\tabgroupwide{5}{Decoding one state}
Parcae, 8 rounds & 40 & 2.6150 & 23.25 & 37.2 \\
Parcae, 11 rounds & 52 & 2.6186 & 21.46 & 37.2 \\
Without phases, with the techniques of Parcae & 24 & 2.6180 & 21.14 & 36.9 \\
Without phases & 24 & 2.6045 & 22.34 & 38.8 \\
Transformer, 12 blocks & 12 & 2.6775 & 19.70 & 35.8 \\
\bottomrule
\end{tabular}
\end{table}

\begin{table}[t]
\centering
\caption{What the $K$ states cost, for Parcae and the polyphase model.
Layers in a row is the number of layer applications that one token waits for, since the $K$ states run as one batch, and layers in total is the number computed.
Latency is the time per generated token for one sequence on one H200 GPU.
The last column is the share of the training tokens after which the validation loss of the polyphase model reaches the final validation loss of Parcae.}
\label{tab:cost}
\vspace{3pt}
\fontsize{8.5}{10.2}\selectfont
\renewcommand{\arraystretch}{1.05}
\setlength{\tabcolsep}{5pt}
\begin{tabular}{@{}l cc cc cc c@{}}
\toprule
& \multicolumn{2}{c}{\hdr{Layers in a row}} & \multicolumn{2}{c}{\hdr{Layers in total}} & \multicolumn{2}{c}{\hdr{Latency (ms per token)}} & \hdr{Tokens to the final} \\
\cmidrule(lr){2-3} \cmidrule(lr){4-5} \cmidrule(lr){6-7}
\hdr{Size} & \hdr{Parcae} & \hdr{Polyphase} & \hdr{Parcae} & \hdr{Polyphase} & \hdr{Parcae} & \hdr{Polyphase} & \hdr{loss of Parcae (\%)} \\
\midrule
140M & 20 & 14 & 20 & 26 & 2.90 & 2.22 & 82 \\
370M & 40 & 28 & 40 & 52 & 6.28 & 4.57 & 83 \\
770M & 60 & 42 & 60 & 78 & 8.80 & 6.63 & 91 \\
1.3B & 80 & 56 & 80 & 104 & 12.37 & 9.36 & 93 \\
\bottomrule
\end{tabular}
\end{table}

\begin{figure}[t]
\centering
\includegraphics[width=\textwidth]{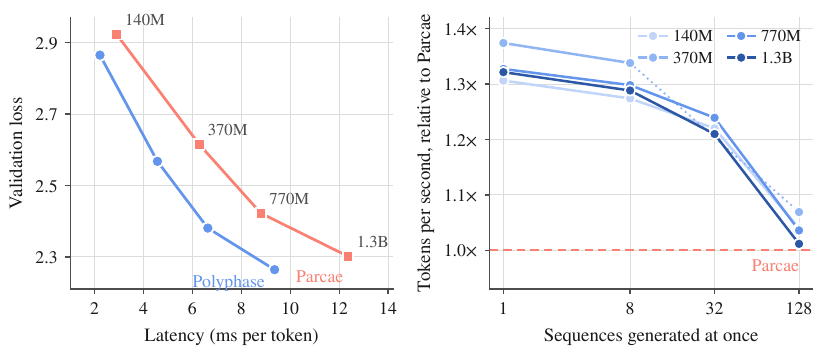}
\caption{Generation with Parcae and the polyphase model at the four sizes, on one H200 GPU. Left: validation loss against the latency of a generated token for one sequence. Right: tokens per second of the polyphase model divided by those of Parcae, against the number of sequences generated at once. Parcae at 370M was not measured at 32 sequences, so the dotted segment joins 8 and 128 sequences.}
\label{fig:decoding}
\end{figure}

\noindent\textbf{Cost.}\quad
Table~\ref{tab:cost} gives the layer applications per token, the latency and the share of the training tokens after which the polyphase model reaches the final validation loss of Parcae, and Figure~\ref{fig:decoding} plots the speed of generation.
For one sequence, the latency per token of the polyphase model is 23\% to 27\% lower than that of Parcae, and with 8 sequences generated at once it generates 1.27 to 1.34 times as many tokens per second.

\clearpage
\section{The \texorpdfstring{$K$}{K} States from the Last \texorpdfstring{$K$}{K} Rounds of One Loop}
\label{app:sequential}

A polyphase model can also take its $K$ states from one loop of $R$ rounds, as its last $K$ rounds, $h_k = h^{(R-K+k)}$ in Equation~(\ref{eq:loss}).
We call this model the sequential form, since its $K$ states are computed one after another.
It costs $K - 1$ more passes of the coda than decoding the last state and no more rounds, but a token waits for all $R$ rounds.
This appendix compares the sequential form with the polyphase model of Section~\ref{sec:computing} at 370M and shows that, with a random number of rounds, its loop becomes a cycle of period $K$.

\begin{table}[t]
\centering
\caption{The sequential form against the polyphase model and Parcae at 370M, all trained on the same 29.6B tokens.
Both polyphase models decode $K = 4$ states.
The polyphase model runs 4 rounds and then one more round for each of its 4 states, and the sequential form runs 8 rounds and decodes the last 4.
The measures are as in Tables~\ref{tab:main} and~\ref{tab:reasoning}, accuracies in percent.
Bold marks the best model of each row.}
\label{tab:forms}
\vspace{3pt}
\fontsize{8.5}{10.2}\selectfont
\renewcommand{\arraystretch}{1.05}
\setlength{\tabcolsep}{9pt}
\begin{tabular}{@{}l ccc@{}}
\toprule
& \hdr{Parcae} & \hdr{Polyphase} & \hdr{Sequential form} \\
\midrule
Layer applications per token, in total & 40 & 52 & 52 \\
Layer applications per token, in a row & 40 & 28 & 40 \\
\midrule
Validation loss $\downarrow$ & 2.6150 & 2.5676 & \textbf{2.5532} \\
LAMBADA accuracy $\uparrow$ & 37.22 & 41.51 & \textbf{42.32} \\
CORE $\uparrow$ & 23.25 & \textbf{24.35} & 24.34 \\
CORE-Extended $\uparrow$ & 14.71 & 14.86 & \textbf{15.78} \\
Multiple-choice mean $\uparrow$ & 50.16 & 50.78 & \textbf{51.84} \\
\midrule
ARC-Challenge $\uparrow$ & 30.72 & 32.59 & \textbf{34.22} \\
ARC-Easy $\uparrow$ & 57.20 & 60.69 & \textbf{61.45} \\
HellaSwag $\uparrow$ & 47.05 & 50.06 & \textbf{50.65} \\
PIQA $\uparrow$ & 68.28 & 68.50 & \textbf{69.59} \\
BBH $\uparrow$ & 11.09 & 12.18 & \textbf{15.88} \\
\bottomrule
\end{tabular}
\end{table}

\noindent\textbf{The sequential form at 370M.}\quad
We train the sequential form at 370M with 8 rounds, of which the last 4 are decoded, and with Gaussian noise of standard deviation 0.02 added to the state after every round.
It computes the 52 layer applications per token of the polyphase model, but 40 of them in a row against 28.
Table~\ref{tab:forms} shows that it reaches a validation loss of 2.5532, against 2.5676 for the polyphase model and 2.6150 for Parcae, and that it is ahead of both on every other measure except CORE, where the two polyphase models are comparable (24.34 against 24.35).
On BBH, it reaches 15.88, against 12.18 for the polyphase model and 11.09 for Parcae.
A token waits for all 8 rounds, and its latency on one H100 GPU is 6.22 ms per token, against 4.36 ms for the polyphase model.

\noindent\textbf{With a random number of rounds, the loop becomes a cycle of period $K$.}\quad
When the number of rounds is sampled at random in training, the stopping round $R$ is random.
The loss is then the cross-entropy averaged over $R$, an average outside the logarithm (Appendix~\ref{app:identity}), and it trains the prediction to be the same at every stopping round.
Let $p^{(R)}(y \mid x)$ denote the prediction of a forward pass that stops at round $R$.
Two consecutive stopping rounds share $K-1$ of their $K$ states, so
\begin{equation}
p^{(R+1)}(y \mid x) - p^{(R)}(y \mid x) = \frac{p\big(y \mid h^{(R+1)}, x\big) - p\big(y \mid h^{(R+1-K)}, x\big)}{K}.
\label{eq:difference}
\end{equation}
The prediction is therefore the same at every stopping round if and only if
\begin{equation}
p\big(y \mid h^{(r+K)}, x\big) = p\big(y \mid h^{(r)}, x\big)
\label{eq:period}
\end{equation}
for every round $r$ from the first window on, that is, if the next-token distributions of the rounds repeat with period $K$ or a divisor of $K$.
For $K = 1$, Equation~(\ref{eq:period}) holds at the fixed point of Section~\ref{sec:point-estimate}.
For $K > 1$, a fixed point still satisfies it, with all $K$ states equal, and $p(h \mid x)$ is then a single point again.
A loop also satisfies it when its states themselves repeat, $h^{(r+K)} = h^{(r)}$, and it passes through $K$ different states in between, which the loss of the average allows, as it does not pull the $K$ states to one point (Section~\ref{sec:k-states}).
On such a cycle, every window of $K$ rounds holds each of the $K$ states once, so $p(h \mid x)$ has weight $1/K$ on each of them whatever the distribution of $R$.
With a fixed number of rounds, $R$ is not sampled, Equation~(\ref{eq:difference}) places no constraint on the states, and the last $K$ states can differ without repeating.
Cycles have been observed before in looped models that decode one state, as a by-product of training.
\citet{geiping2025scaling} report orbits on some tokens, \citet{leng2026looping} find a limit cycle of period 4 under a fixed number of rounds and truncated backpropagation and a fixed point under a random number of rounds, and small looped networks show limit cycles on parity and on mazes \citep{kaissis2026step,knutson2024logical}.
Stable invariant models extend deep equilibrium models by design to dynamics that converge to an invariant set, such as a limit cycle, and decode one point that represents the set \citep{konishi2023stable}.
Equation~(\ref{eq:period}) ties the period to the number of states that are decoded, which we test below for every $K$ from 2 to 8.

\noindent\textbf{Setup.}\quad
At 370M, we train the sequential form with a random number of rounds, sampled for each sequence with a mean of 8, and decode the last $K$ rounds for every $K$ from 2 to 8.
With $K = 4$, we also vary the standard deviation of a Gaussian noise added to every coordinate of the state after every round.
For the cycle, we run a trained model for 16 or more rounds on the validation set and record the loss of each round decoded alone and the distance between the states of two rounds.

\begin{figure}[t]
\centering
\includegraphics[width=\textwidth]{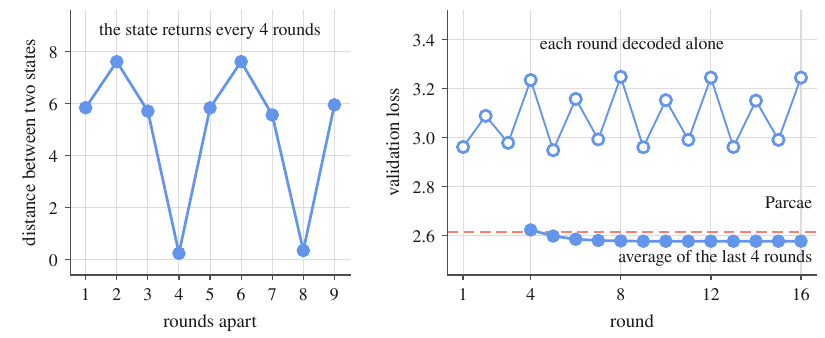}
\caption{The loop of the sequential form at 370M with $K = 4$. Left: mean distance between the states of two rounds against the number of rounds between them, as the root mean square over the coordinates of the state. Right: validation loss when each round is decoded alone and when the next-token distributions of the last four rounds are averaged, with the validation loss of Parcae at 8 rounds.}
\label{fig:cycle}
\end{figure}

\begin{table}[t]
\centering
\caption{The period of the loop for each number $K$ of decoded rounds, in the sequential form at 370M.
Distances are the mean distance between the states of two rounds, as the root mean square over the coordinates of the state.
The models with $K = 6$ and $K = 7$ are measured after 14.5\% of the training run, the others at its end.}
\label{tab:period}
\vspace{3pt}
\fontsize{8.5}{10.2}\selectfont
\renewcommand{\arraystretch}{1.05}
\setlength{\tabcolsep}{9pt}
\begin{tabular}{@{}l ccccccc@{}}
\toprule
\hdr{Rounds decoded, $K$} & 2 & 3 & 4 & 5 & 6 & 7 & 8 \\
\midrule
Period of the states & 2 & 3 & 4 & 5 & 6 & 7 & 8 \\
Distance, $K$ rounds apart & 0.64 & 0.23 & 0.24 & 0.09 & 0.21 & 0.32 & 0.20 \\
Distance, 1 round apart & 34.51 & 10.59 & 5.84 & 1.79 & 2.34 & 2.28 & 3.44 \\
\bottomrule
\end{tabular}
\end{table}

\noindent\textbf{The cycle in trained models.}\quad
If Equation~(\ref{eq:period}) holds, the state should return after $K$ rounds, the losses of the rounds decoded alone should repeat with period $K$, and the loss of the average of the last $K$ rounds should be the same at every stopping round.
Figure~\ref{fig:cycle} shows all three for $K = 4$.
States four rounds apart are at a distance of 0.24, against 5.84 for consecutive rounds.
The losses of the rounds decoded alone repeat as 2.96, 3.15, 2.99 and 3.25, and the loss of the average of the last four rounds is 2.579 at round 8 and 2.578 at every round from 9 to 16.
For every $K$ from 2 to 8, the states return after $K$ rounds (Table~\ref{tab:period}).
With backpropagation through 8 rounds instead of 4, or with a mean of 16 rounds instead of 8, the model that decodes four rounds keeps a period of 4, and all four models for which we stored early checkpoints have the cycle within the first 15\% of training.
The validation loss at 16 rounds is 2.595 for $K = 2$, 2.580 for $K = 3$, 2.578 for $K = 4$, 2.555 for $K = 5$ and 2.554 for $K = 8$.
With noise of standard deviation 0, 0.02, 0.2, 0.8 and 3.2, the validation loss is 2.579, 2.578, 2.581, 2.584 and 2.593, and the period stays 4.
When the noise is switched off at evaluation, the validation loss of the last three models changes by 0.0003, 0.0011 and 0.0023.
The sequential form of Table~\ref{tab:forms}, trained with a fixed number of rounds, has no cycle.
Inside its 8 rounds, the distance between two states grows with the number of rounds between them, from 0.87 for consecutive rounds to 1.45 four rounds apart.
The average of its last four rounds has a validation loss of 2.554, against 2.924 for the best of these rounds decoded alone, the same difference of 0.370 as with a random number of rounds (2.579 against 2.949).

\begin{table}[t]
\centering
\caption{Ways of combining the states of a loop at 370M parameters and 29.6B tokens.
Layers is the number of layer applications per token, and the three measures are as in Table~\ref{tab:main}.
The first group decodes one state.
The second group is the sequential form trained with the techniques of Parcae, and its two rows differ in the loss, which is the average of the losses of the last 4 rounds or the loss of the average of Equation~(\ref{eq:loss}).
The third group is trained without the techniques of Parcae.}
\label{tab:controls}
\vspace{3pt}
\fontsize{8.5}{10.2}\selectfont
\renewcommand{\arraystretch}{1.05}
\setlength{\tabcolsep}{7pt}
\begin{tabular}{@{}l c c c c@{}}
\toprule
\hdr{Model} & \hdr{Layers} & \hdr{Val. loss $\downarrow$} & \hdr{LAMBADA acc. $\uparrow$} & \hdr{CORE $\uparrow$} \\
\midrule
\tabgroupwide{5}{Decoding one state}
Transformer, 12 blocks & 12 & 2.6775 & 35.82 & 19.70 \\
Transformer, 12 blocks, mixture of 4 softmaxes & 12 & 2.6640 & 35.63 & 20.31 \\
Parcae, 8 rounds & 40 & 2.6150 & 37.22 & 23.25 \\
Parcae, 11 rounds & 52 & 2.6186 & 37.16 & 21.46 \\
Parcae, 8 rounds, mixture of 4 softmaxes & 40 & 2.6060 & 40.07 & 22.51 \\
Without phases, 4 rounds & 24 & 2.6045 & 38.77 & 22.34 \\
\midrule
\tabgroupwide{5}{Sequential form, with the techniques of Parcae}
Average of the losses of the 4 rounds & 52 & 2.6214 & 36.81 & 20.37 \\
\ours Loss of the average & 52 & 2.5779 & 40.33 & 22.39 \\
\midrule
\tabgroupwide{5}{Without the techniques of Parcae}
\ours Polyphase & 52 & 2.5676 & 41.51 & \textbf{24.35} \\
\ours Sequential form & 52 & \textbf{2.5532} & \textbf{42.32} & 24.34 \\
\bottomrule
\end{tabular}
\end{table}

\noindent\textbf{How the $K$ states are combined.}\quad
Table~\ref{tab:controls} varies how the states of a loop are combined at 370M.
Trained on the average of the losses of its last four rounds, the sequential form ends at a validation loss of 2.6214, above Parcae, against 2.5779 when it is trained on the loss of the average.
Its states then stop differing, with consecutive rounds 0.049 apart against 5.84 under the loss of the average, and the loop settles to a fixed point, consistent with Equation~(\ref{eq:identity}), in which the average of the losses exceeds the loss of the average by a divergence that is zero only when all states give the next token the same probability.
The gain is lost as well when the same four states are combined in another way (Table~\ref{tab:combine}).
Averaging their next-token distributions gives 2.579, decoding the average of the four states once gives 2.700, and averaging their four vectors of logits gives 2.734.
Each state decoded alone gives between 2.95 and 3.25, above the 2.615 of Parcae (Figure~\ref{fig:cycle}, right), so the prediction is a mixture that no single state of the loop gives.
A mixture computed from one state recovers a small part of the gain, as four softmaxes at the output of Parcae lower its validation loss by 0.009, against 0.047 for the polyphase model and 0.062 for the sequential form.

\begin{table}[t]
\centering
\caption{Four ways of reading the same four states of the sequential form at 370M, without retraining.}
\label{tab:combine}
\vspace{3pt}
\fontsize{8.5}{10.2}\selectfont
\renewcommand{\arraystretch}{1.05}
\setlength{\tabcolsep}{10pt}
\begin{tabular}{@{}l c@{}}
\toprule
\hdr{Reading} & \hdr{Val. loss $\downarrow$} \\
\midrule
One state alone & 2.95 to 3.25 \\
Average of the four states, decoded once & 2.700 \\
Average of the four vectors of logits & 2.734 \\
\ours Average of the four next-token distributions & \textbf{2.579} \\
\bottomrule
\end{tabular}
\end{table}

\FloatBarrier
\section{The Polyphase Model with a Gate}
\label{app:gate}

The polyphase model computes its $K$ states at every token.
The polyphase model with a gate decides at each token whether to compute them, so that a token that the state after $R$ rounds already predicts well takes fewer layer applications.

\noindent\textbf{The gate.}\quad
The gate is one number per token, computed from the state after $R$ rounds:
\begin{equation}
g = \sigma\Big(w^{\top} h^{(R)} / \mathrm{rms}\big(h^{(R)}\big) + c\Big),
\label{eq:gate}
\end{equation}
where $\sigma$ is the logistic function, $w$ is a learned vector and $c$ a learned scalar.
The model has two predictions of the next token.
The first decodes the state after $R$ rounds alone, $p_0(y \mid x) = p(y \mid h^{(R)}, x)$.
The second, $p_K(y \mid x)$, is the average of Equation~(\ref{eq:average}) over the $K$ states, in which the gate scales the distance of each state from the state after $R$ rounds, so that $h_k$ is replaced by $h^{(R)} + g\,(h_k - h^{(R)})$.
A token whose gate is open, $g > 1/2$, is predicted with $p_K$.
A token whose gate is closed is predicted with $p_0$ and its $K$ states are not computed, and in the rounds that compute the $K$ states of the other tokens, these tokens attend to the keys and values that it computed in round $R$.
Training computes both predictions at every token for the loss below, and the other tokens attend to a token whose gate is closed in the same way.

\noindent\textbf{Training.}\quad
Following networks that learn how much to compute, we read $g$ as the probability that a token computes its $K$ states \citep{banino2021pondernet} and charge a cost $\lambda$ for computing them \citep{graves2016adaptive}.
The loss of a token is then the expected loss of its two predictions plus the expected cost:
\begin{equation}
\mathcal{L}_{\mathrm{gate}} = (1 - g)\,\big[-\log p_0(y \mid x)\big] + g\,\big[-\log p_K(y \mid x)\big] + \lambda\, g.
\label{eq:gate-loss}
\end{equation}
For fixed predictions $p_0$ and $p_K$, the loss is linear in $g$ and decreases with $g$ at the tokens where the $K$ states lower the loss by more than $\lambda$, so it is lowest with the gate open at these tokens and closed at the others.
We set $\lambda = 0.05$ nats, guided by the average per-token loss reduction of $0.0496$ nats observed when using four phases in a preliminary experiment.
The total loss is $(1 - \rho)\,\mathcal{L}_{\mathrm{all}} + \rho\,\mathcal{L}_{\mathrm{gate}}$, where $\mathcal{L}_{\mathrm{all}} = 0.25\,[-\log p_0] + 0.25\,[-\log p_2] + 0.5\,[-\log p_K]$ trains the predictions at every token whatever its gate, $p_2$ is the average over two opposite states, and $\rho$ rises linearly from 0 to $1/2$ between 7\% and 22\% of the training steps.
The other settings are those of the polyphase model in Section~\ref{sec:pretraining}.

\begin{table}[t]
\centering
\caption{The polyphase model with a gate after pretraining, next to Parcae and the polyphase model of Table~\ref{tab:main}.
Open is the share of validation tokens whose gate is open, which compute the $K$ states, and Layers is the number of layer applications per token, on average over the tokens for the model with a gate.
Bold marks the best model of each size.}
\label{tab:gate}
\vspace{3pt}
\fontsize{8.5}{10.2}\selectfont
\renewcommand{\arraystretch}{1.05}
\setlength{\tabcolsep}{7pt}
\begin{tabular}{@{}l c c c c c@{}}
\toprule
\hdr{Model} & \hdr{Open (\%)} & \hdr{Layers} & \hdr{Val. loss $\downarrow$} & \hdr{LAMBADA acc. $\uparrow$} & \hdr{CORE $\uparrow$} \\
\midrule
\tabgroupwide{6}{140M parameters}
Parcae & -- & 20 & 2.9232 & 27.73 & 14.50 \\
Polyphase & 100 & 26 & \textbf{2.8650} & \textbf{32.14} & \textbf{15.85} \\
\ours Polyphase with a gate & 54.9 & 19.7 & 2.8811 & 30.74 & 15.83 \\
\midrule
\tabgroupwide{6}{370M parameters}
Parcae & -- & 40 & 2.6150 & 37.22 & 23.25 \\
Polyphase & 100 & 52 & \textbf{2.5676} & 41.51 & 24.35 \\
\ours Polyphase with a gate & 47.4 & 37.3 & 2.5718 & \textbf{41.96} & \textbf{24.72} \\
\midrule
\tabgroupwide{6}{770M parameters}
Parcae & -- & 60 & 2.4223 & 46.87 & 28.61 \\
Polyphase & 100 & 78 & \textbf{2.3807} & 51.12 & \textbf{31.21} \\
\ours Polyphase with a gate & 38.8 & 52.3 & 2.3951 & \textbf{52.07} & 30.84 \\
\midrule
\tabgroupwide{6}{1.3B parameters}
Parcae & -- & 80 & 2.3014 & 52.28 & 33.72 \\
Polyphase & 100 & 104 & \textbf{2.2643} & 56.47 & \textbf{36.38} \\
\ours Polyphase with a gate & 34.0 & 67.0 & 2.2788 & \textbf{57.21} & 34.89 \\
\bottomrule
\end{tabular}
\end{table}

\begin{figure}[t]
\centering
\includegraphics[width=\textwidth]{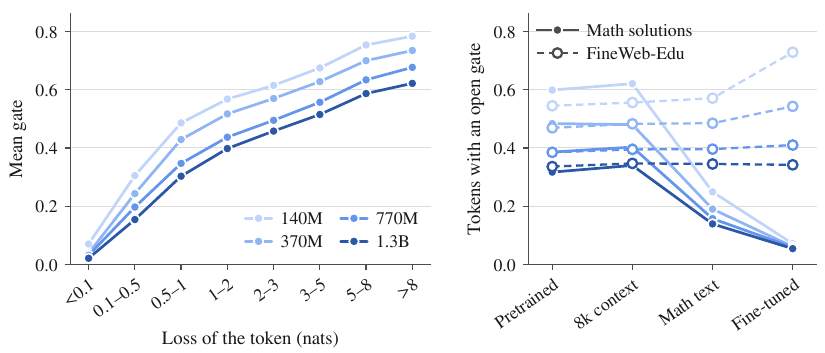}
\caption{Where the gate is open. Left: mean gate over the validation tokens grouped by the loss of the model on them, after pretraining, at four sizes. Right: share of tokens with an open gate after pretraining and after each of the three post-training stages, on the solutions of held-out problems of OpenMathInstruct-2 and on the validation documents of FineWeb-Edu, at the same four sizes.}
\label{fig:gate}
\end{figure}

\noindent\textbf{The gate opens at the tokens that are hard to predict.}\quad
Figure~\ref{fig:gate} (left) groups the validation tokens by the loss of the model on them.
At every size, the mean gate rises with this loss, from between 0.02 and 0.07 for the tokens with a loss below 0.1 nats to between 0.62 and 0.78 for those with a loss above 8 nats.
At 370M, the $K$ states lower the loss by 0.0002 nats on the first of these groups and by 0.05 to 0.10 nats on the tokens with a loss between 1 and 8 nats.

\noindent\textbf{With the gate, the model takes fewer layer applications than Parcae and has a lower validation loss.}\quad
Table~\ref{tab:gate} compares the three models after pretraining.
The gate is open at 54.9\% of the tokens at 140M and at 34.0\% at 1.3B.
The model then takes 19.7, 37.3, 52.3 and 67.0 layer applications per token on average at the four sizes, against 20, 40, 60 and 80 for Parcae.
Its validation loss is 0.023 to 0.043 below that of Parcae and 0.004 to 0.016 above that of the polyphase model, and its LAMBADA accuracy and CORE are above those of Parcae at every size.
At 1.3B on one H200 GPU, a generated token takes 9.30 ms when its gate is open and 7.89 ms when it is closed, 8.36 ms on average, against 9.36 ms for the polyphase model and 12.37 ms for Parcae.

\begin{table}[t]
\centering
\caption{The polyphase model with a gate after the post-training of Section~\ref{sec:reasoning}.
GSM8K and MATH-500 are the share of problems solved (\%).
On GSM8K and MATH-500, the model with a gate computes its $K$ states only at the tokens whose gate is open, and on LAMBADA at every token.
The last two columns give the share of tokens with an open gate (\%) after pretraining and after post-training, on the solutions of held-out problems of OpenMathInstruct-2 and on the validation documents of FineWeb-Edu.}
\label{tab:gate-posttrain}
\vspace{3pt}
\fontsize{8.5}{10.2}\selectfont
\renewcommand{\arraystretch}{1.05}
\setlength{\tabcolsep}{6pt}
\begin{tabular}{@{}l c c c c c@{}}
\toprule
& & & & \multicolumn{2}{c}{\hdr{Open gates, before $\rightarrow$ after (\%)}} \\
\cmidrule(lr){5-6}
\hdr{Model} & \hdr{GSM8K $\uparrow$} & \hdr{MATH-500 $\uparrow$} & \hdr{LAMBADA acc. $\uparrow$} & \hdr{Math solutions} & \hdr{FineWeb-Edu} \\
\midrule
\tabgroupwide{6}{140M parameters}
Parcae & 5.9 & 3.4 & 23.68 & -- & -- \\
Polyphase & 5.8 & 2.4 & 28.45 & -- & -- \\
\ours Polyphase with a gate & 5.9 & 1.6 & 26.74 & 59.9 $\rightarrow$ 7.1 & 54.5 $\rightarrow$ 72.9 \\
\midrule
\tabgroupwide{6}{370M parameters}
Parcae & 12.7 & 4.0 & 34.33 & -- & -- \\
Polyphase & 19.7 & 6.2 & 36.13 & -- & -- \\
\ours Polyphase with a gate & 17.7 & 5.4 & 37.90 & 48.4 $\rightarrow$ 6.1 & 46.9 $\rightarrow$ 54.3 \\
\midrule
\tabgroupwide{6}{770M parameters}
Parcae & 27.7 & 7.6 & 41.28 & -- & -- \\
Polyphase & 29.6 & 9.8 & 47.14 & -- & -- \\
\ours Polyphase with a gate & 28.4 & 8.6 & 46.13 & 38.6 $\rightarrow$ 5.9 & 38.5 $\rightarrow$ 41.0 \\
\midrule
\tabgroupwide{6}{1.3B parameters}
Parcae & 39.4 & 12.0 & 45.04 & -- & -- \\
Polyphase & 42.8 & 13.6 & 52.26 & -- & -- \\
\ours Polyphase with a gate & 41.2 & 13.0 & 53.79 & 31.7 $\rightarrow$ 5.4 & 33.6 $\rightarrow$ 34.2 \\
\bottomrule
\end{tabular}
\end{table}

\noindent\textbf{After post-training, the gate is closed on most tokens of a math solution.}\quad
We post-train the model with a gate with the three stages of Section~\ref{sec:reasoning-setup} and the same cost $\lambda$.
Table~\ref{tab:gate-posttrain} shows that on GSM8K it is comparable to the two other models at 140M and between them at 370M, 770M and 1.3B, with 17.7\%, 28.4\% and 41.2\%.
On the solutions of held-out problems, the share of tokens with an open gate falls from 59.9\%, 48.4\%, 38.6\% and 31.7\% after pretraining to 7.1\%, 6.1\%, 5.9\% and 5.4\% after post-training at the four sizes, while on FineWeb-Edu it rises by 0.6 to 18.4 points (Figure~\ref{fig:gate}, right).
When the model writes its own solutions, the gate is open at 9.0\%, 8.5\%, 7.1\% and 6.0\% of the generated tokens on GSM8K at the four sizes and at 1.7\%, 1.6\%, 1.7\% and 1.9\% on MATH-500.
Computing the $K$ states only at these tokens, as in Table~\ref{tab:gate-posttrain}, it solves 5.9\%, 17.7\%, 28.4\% and 41.2\% of GSM8K, against 5.9\%, 17.7\%, 28.7\% and 42.6\% when it computes them at every token, and 1.6\%, 5.4\%, 8.6\% and 13.0\% of MATH-500, against 1.4\%, 4.8\%, 8.0\% and 12.8\%.
It then generates 1.12 to 1.39 times as many tokens per second.

\begin{figure}[t]
\centering
\includegraphics[width=\textwidth]{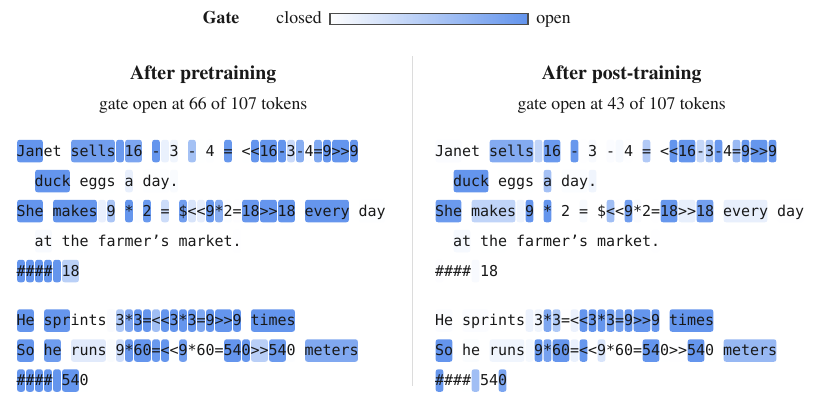}
\caption{The gate on the tokens of the reference solutions of two GSM8K test problems, for the polyphase model with a gate at 1.3B after pretraining (left) and after post-training (right). The background of a token is darker the more its gate is open.}
\label{fig:gate-tokens}
\end{figure}

\noindent\textbf{At 770M and 1.3B, the gate stays open at the results of calculations.}\quad
On the reference solutions of the GSM8K test problems, the gate is open at 64.8\%, 56.3\%, 48.7\% and 42.5\% of the tokens after pretraining at the four sizes and at 42.2\%, 32.4\%, 30.6\% and 28.0\% after post-training.
Figure~\ref{fig:gate-tokens} shows two of these solutions at 1.3B.
These solutions write each calculation as an expression and its result, as in \texttt{<{}<16-3-4=9>{}>}.
After post-training at 770M and 1.3B, the gate is open at 71.0\% and 63.2\% of the tokens of the results, where the $K$ states lower the loss by 0.40 and 0.36 nats, against 30.7\% and 25.5\% of the tokens of the expressions, where they raise it by 0.05.
At 140M and 370M, the gate is open at 25.1\% and 23.2\% of result tokens, compared with 38.3\% and 31.0\% of expression tokens, respectively. Overall, the two larger models activate the gate less frequently across all solution tokens, yet more frequently at the results of calculations.

\noindent\textbf{The gate distinguishes computing a result from reporting it.}\quad
In the two solutions of Figure~\ref{fig:gate-tokens}, the same numerical answer can receive markedly different gate values
depending on its role in the solution.
After post-training, the gate value for ``18'' is 0.9842 when it first appears
as the result of $9 \times 2$, but falls to 0.0007 when the answer is repeated
in the final answer field.
Similarly, the gate value for the first token of ``540'' drops from 1.0000 to 0.0014.
Across the reference solutions of all 1,319 GSM8K test
problems, the average loss reduction per gate activation at 1.3B increases by 54\% after post-training, from 0.151 to 0.233 nats.
These observations suggest that the model learns to allocate additional computation
according to the contextual role of a token, as illustrated by the contrast between computing
a result and reporting it in the final answer.

\FloatBarrier
\section{Our Parcae Runs and the Released Weights}
\label{app:pipeline}

\begin{table}[h]
\centering
\caption{Our Parcae at 1.3B, the released Parcae weights of the same size and a 3.5B Parcae model in our evaluation pipeline.
CORE and CORE-Extended are in percent, LAMBADA is given as accuracy (\%) and perplexity, and MC is the mean over the eight multiple-choice tasks.
The 3.5B model was evaluated at 94.5\% of its training run, after 262B tokens, and scores CORE with the special token that the evaluation code prepends to each prompt, so its CORE is not given.}
\label{tab:pipeline}
\vspace{3pt}
\fontsize{8.5}{10.2}\selectfont
\renewcommand{\arraystretch}{1.05}
\setlength{\tabcolsep}{6pt}
\begin{tabular}{@{}l c cc cc c@{}}
\toprule
& & & & \multicolumn{2}{c}{\hdr{LAMBADA}} & \\
\cmidrule(lr){5-6}
\hdr{Model} & \hdr{Tokens} & \hdr{CORE} & \hdr{CORE-Ext.} & \hdr{Acc.} & \hdr{PPL} & \hdr{MC} \\
\midrule
\tabgroupwide{7}{1.3B}
Parcae, released weights & 104B & 28.49 & 17.13 & 44.2 & 14.63 & 54.7 \\
Parcae, trained by us & 104B & 33.72 & 20.98 & 52.3 & 9.76 & 58.5 \\
\ours Polyphase & 104B & 36.38 & 22.27 & 56.5 & 8.07 & 60.3 \\
\midrule
\tabgroupwide{7}{3.5B}
Parcae, trained by us & 262B & -- & -- & 58.0 & 6.94 & 61.9 \\
\bottomrule
\end{tabular}
\end{table}

To check our Parcae baseline, we evaluate the released weights of Parcae at 1.3B in the same pipeline (Table~\ref{tab:pipeline}).
Our Parcae, trained with the recipe of its release, is better than the released weights on every measure, with CORE 33.72 against 28.49.
A Parcae model with 3.5B parameters, trained by us on 262B tokens, reaches a LAMBADA accuracy of 58.0\% and a multiple-choice mean of 61.9\%, against 56.5\% and 60.3\% for the polyphase model at 1.3B trained on 104B tokens.

\end{document}